\documentclass{article}

\usepackage{microtype}
\usepackage{graphicx}
\usepackage{subcaption}
\usepackage{booktabs}
\usepackage{multirow}
\usepackage{makecell}
\usepackage{pifont}
\usepackage{xcolor}
\usepackage{colortbl}
\usepackage{tabularx}
\usepackage{enumitem}
\usepackage{placeins}
\usepackage{hyperref}

\usepackage[preprint]{icml2027}
\usepackage{amsmath}
\usepackage{amssymb}
\usepackage{mathtools}
\usepackage{amsthm}
\usepackage{iftex}
\ifXeTeX
  \usepackage{fontspec}
  \usepackage{mathptmx}
\fi
\usepackage[capitalize,noabbrev]{cleveref}

\definecolor{cgreen}{HTML}{3B7A47}
\definecolor{cred}{HTML}{A63838}
\definecolor{oursbg}{HTML}{EAF4EC}
\definecolor{subhdr}{HTML}{EAF4EC}

\definecolor{best1}{HTML}{DCEFE2}
\definecolor{best1txt}{HTML}{1B4D32}
\definecolor{best2}{HTML}{EEF6F0}
\definecolor{zerotxt}{HTML}{A6A6A6}
\definecolor{hdrdeep}{HTML}{23533A}
\definecolor{hdrsage}{HTML}{DDEBE0}
\definecolor{hdrwarm}{HTML}{F1EEE7}
\definecolor{secgreen}{HTML}{23533A}
\definecolor{rulesage}{HTML}{A9C4B1}
\definecolor{refrow}{HTML}{F4F2EC}
\newcommand{\best}[1]{\cellcolor{best1}\textbf{\textcolor{best1txt}{#1}}}
\newcommand{\secbest}[1]{\cellcolor{best2}\underline{#1}}
\newcommand{\zval}{\textcolor{zerotxt}{0.0}}
\newcommand{\hdrpad}{\dimexpr\tabcolsep-1.2pt\relax}
\newcommand{\bannerw}[2]{\multicolumn{#1}{>{\columncolor{hdrwarm}[\hdrpad][\hdrpad]}c}{\textbf{#2}}}
\newcommand{\banners}[2]{\multicolumn{#1}{>{\columncolor{hdrsage}[\hdrpad][\hdrpad]}c}{\textbf{\textcolor{best1txt}{#2}}}}
\newcommand{\bannerd}[2]{\multicolumn{#1}{>{\columncolor{hdrdeep}[\hdrpad][\hdrpad]}c}{\textbf{\textcolor{white}{#2}}}}
\newcommand{\secrow}[2]{\multicolumn{#1}{l}{\textit{\textbf{\textcolor{secgreen}{#2}}}}\\[-2pt]%
  \arrayrulecolor{rulesage}\specialrule{0.4pt}{0pt}{2pt}\arrayrulecolor{black}}
\newcolumntype{Y}{>{\centering\arraybackslash}X}
\newcolumntype{Z}[1]{>{\hsize=#1\hsize\centering\arraybackslash}X}
\newcommand{\apptable}{\centering\footnotesize\setlength{\tabcolsep}{4pt}\renewcommand{\arraystretch}{1.22}}

\makeatletter
\def\section{\@startsection{section}{1}{\z@}{-0.12in plus -1.5pt minus -1pt}{0.02in plus 0.5pt}{\large\bf\raggedright}}
\def\subsection{\@startsection{subsection}{2}{\z@}{-0.10in plus -1.5pt minus -1pt}{0.01in plus 0.5pt}{\normalsize\bf\raggedright}}
\def\paragraph{\@startsection{paragraph}{4}{\z@}{1.2ex plus 1.5pt minus 0.5pt}{-1em}{\normalsize\bf}}
\makeatother
\AtBeginDocument{%
  \setlength{\abovedisplayskip}{4pt plus 1.5pt minus 1.5pt}%
  \setlength{\belowdisplayskip}{4pt plus 1.5pt minus 1.5pt}%
  \setlength{\abovedisplayshortskip}{2pt plus 1pt minus 1pt}%
  \setlength{\belowdisplayshortskip}{2pt plus 1pt minus 1pt}%
  \captionsetup[table]{position=below}%
  \setlength{\dbltextfloatsep}{14pt plus 1.5pt minus 1.5pt}%
  \setlength{\textfloatsep}{14pt plus 1.5pt minus 1.5pt}%
  \setlength{\parskip}{5.8pt plus 1.2pt minus 0.6pt}%
}

\newcommand{\cmark}{\textcolor{cgreen}{\ding{51}}}
\newcommand{\xmark}{\textcolor{cred}{\ding{55}}}
\newcommand{\rua}{\textsc{RUA-Arena}}
\newcommand{\drsi}{\Delta_{\mathrm{RSI}}}

\icmltitlerunning{RUA-Arena: Benchmarking Recursive Self-Improvement for Robot-Use Agents}

\begin{document}

\twocolumn[
\icmltitle{\texorpdfstring{{\fontsize{13.5}{16}\selectfont RUA-Arena: Benchmarking Recursive Self-Improvement for Robot-Use Agents}}{RUA-Arena: Benchmarking Recursive Self-Improvement for Robot-Use Agents}}

\icmlsetsymbol{corr}{$\dagger$}

\begin{icmlauthorlist}
\icmlauthor{Xingwu Zhang}{polyu}
\icmlauthor{Jingyi Zhang}{ntu}
\icmlauthor{Yuxi Wei}{hku}
\icmlauthor{Fan Feng}{cuhk}
\icmlauthor{Duanyang Du}{aberdeen}
\icmlauthor{Changxu Wei}{polyu}
\icmlauthor{Zhiyu Zheng}{polyu}
\icmlauthor{Dongzhou Cheng}{sii}
\icmlauthor{Xiaojuan Qi}{hku}
\icmlauthor{Jiangning Zhang}{zju}
\icmlauthor{Jiaxing Huang}{polyu,corr}
\end{icmlauthorlist}

\icmlaffiliation{polyu}{The Hong Kong Polytechnic University}
\icmlaffiliation{ntu}{Nanyang Technological University}
\icmlaffiliation{hku}{The University of Hong Kong}
\icmlaffiliation{cuhk}{The Chinese University of Hong Kong}
\icmlaffiliation{aberdeen}{University of Aberdeen}
\icmlaffiliation{sii}{Shanghai Innovation Institute}
\icmlaffiliation{zju}{Zhejiang University}
\icmlcorrespondingauthor{Jiaxing Huang}{jiaxing.huang@polyu.edu.hk}

\icmlkeywords{Robot-Use Agents, Recursive Self-Improvement, Agent Harnesses, Out-of-Distribution Generalization, Robotic Manipulation, ICML}

\vskip 0.08in
{\captionsetup{hypcap=false}\begin{center}
\includegraphics[width=\textwidth]{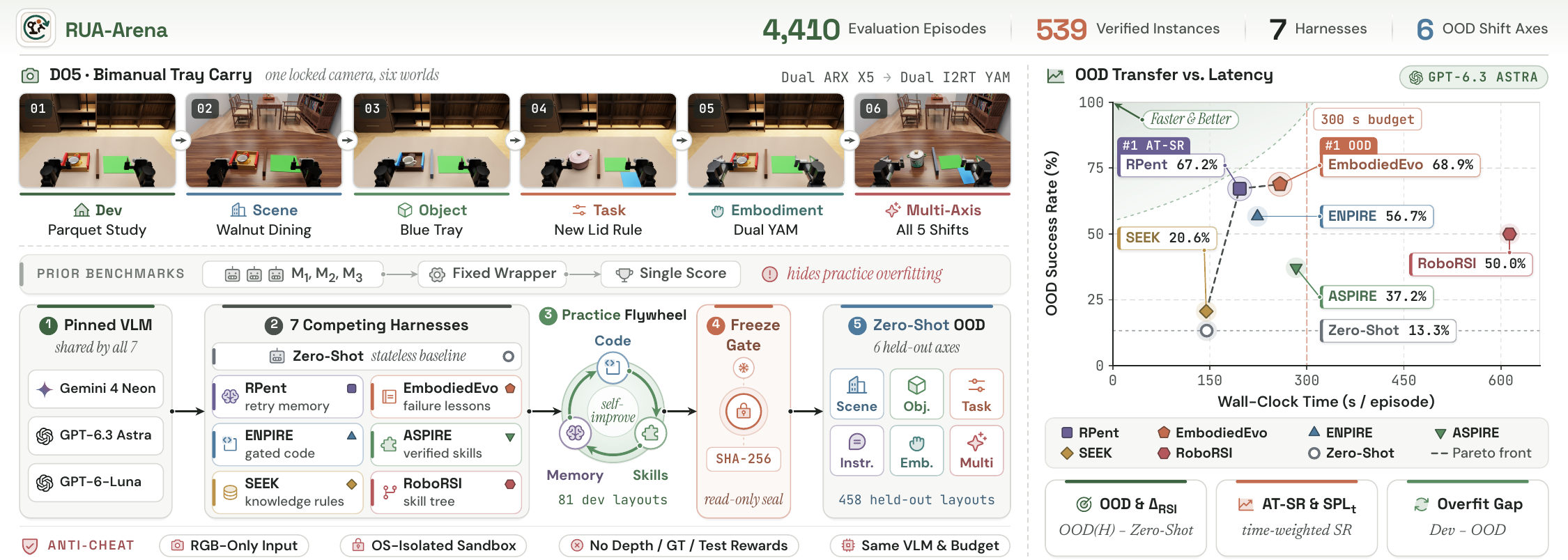}
\captionof{figure}{\textbf{Overview of \rua{}.} With the base model held fixed, six adaptive harnesses practice on development tasks, after which their artifacts are frozen and compared with a zero-shot baseline under six distribution shifts. The right panel plots out-of-distribution (OOD) transfer against mean episode latency on GPT-6.3~Astra.}
\label{fig:teaser}
\end{center}}
\vskip 0.08in
]

\printAffiliationsAndNotice{\textsuperscript{$\dagger$}Corresponding author. }

\begin{abstract}
Robot-Use Agents (RUAs) pair a foundation model with a software harness of code, skills, and memory, enabling iterative self-improvement through physical trial and error.
Existing robotics benchmarks mainly compare models under one fixed harness or examine self-improvement within a single system, leaving open how competing harnesses transfer beyond their practice environments.
We introduce \textbf{\rua{}}, a harness-centric benchmark for embodied recursive self-improvement that compares seven harnesses on three base models across four robots and eight indoor scenes, totaling 4,410 evaluation episodes drawn from 539 verified instances.
Under a Practice $\rightarrow$ Freeze $\rightarrow$ Transfer protocol, six adaptive harnesses and a zero-shot baseline are evaluated across five targeted shifts in scene, object, task rule, instruction, and embodiment, plus a compositional split, under RGB-only observation and isolated verification.
Our evaluations show that self-improvement transfers strongly on capable base models, where the best adaptive harness reaches 68.9\% held-out success, but stalls on weaker ones.
The leading harness also shifts across base models and under wall-clock time constraints.
The project page and leaderboard are available at \url{https://xwzhang221.github.io/RUA-Arena/}.
\end{abstract}

\begin{table*}[t]
\centering
\small
\setlength{\tabcolsep}{5.0pt}
\renewcommand{\arraystretch}{1.15}
\resizebox{\textwidth}{!}{%
\begin{tabular}{lccccccccc}
\toprule
\multirow{2.7}{*}{\textbf{Benchmark}} & \multicolumn{2}{c}{\textbf{Environment}} &
\multicolumn{3}{c}{\textbf{Generalization}} &
\multicolumn{4}{c}{\textbf{Evaluation Protocol}} \\
\cmidrule(lr){2-3} \cmidrule(lr){4-6} \cmidrule(lr){7-10}
 & \makecell{Multi-\\Scene}
 & \makecell{Cross-\\Embodiment}
 & \makecell{Controlled\\OOD}
 & \makecell{Task Rule\\Shift}
 & \makecell{Multi-Axis\\Shift}
 & \makecell{RUA-\\Native}
 & \makecell{RSI\\Transfer}
 & \makecell{Harness-\\Centric}
 & \makecell{Anti-\\Cheat} \\
\midrule
CaP-Bench (CaP-X)~\citep{fu2026capx}           & \cmark & \xmark & \cmark & \xmark & \xmark & \cmark & \xmark & \xmark & \xmark \\
RoboDojo~\citep{chen2026robodojo}              & \cmark & \xmark & \cmark & \xmark & \xmark & \xmark & \xmark & \xmark & \xmark \\
EmbodiedSWE~\citep{shen2026embodiedswe}        & \cmark & \cmark & \xmark & \xmark & \xmark & \xmark & \xmark & \xmark & \xmark \\
RobotAgentBench~\citep{mao2026robotagentbench} & \cmark & \xmark & \cmark & \xmark & \xmark & \cmark & \xmark & \xmark & \xmark \\
Embodied First Exam~\citep{wang2026efe}        & \cmark & \cmark & \xmark & \xmark & \xmark & \cmark & \xmark & \xmark & \xmark \\
RoboWild~\citep{xlang2026robowild}             & \cmark & \cmark & \cmark & \xmark & \xmark & \cmark & \xmark & \xmark & \xmark \\
EmbodiVerse~\citep{mirros2026embodiverse}      & \cmark & \cmark & \cmark & \xmark & \xmark & \cmark & \xmark & \xmark & \xmark \\
\midrule
\rowcolor{oursbg}
\textbf{\rua{} (Ours)}                         & \cmark & \cmark & \cmark & \cmark & \cmark & \cmark & \cmark & \cmark & \cmark \\
\bottomrule
\end{tabular}%
}
\caption{\textbf{Comparison of \rua{} with existing robot manipulation and agent benchmarks.}}
\label{tab:benchmark_comparison}
\end{table*}

\section{Introduction}
\label{sec:intro}

Language models have advanced robotic manipulation through skill selection and feedback-driven planning~\citep{ahn2022saycan,huang2022inner}, and more recently through executable programs and visually grounded manipulation~\citep{liang2023cap,huang2023voxposer,liu2024moka,huang2024rekep}. Building on these advances, Robot-Use Agents (RUAs) have emerged, pairing a foundation model with a software harness through which it perceives the scene and controls the robot~\citep{cheng2026gptpolicy,si2026pyrualean,gao2026hexashell,yuan2026unirobotagent,si2026pyruacoder,tang2026pear,guo2026fastrua}. Although some RUAs fine-tune their underlying model~\citep{tang2026pear,guo2026fastrua}, harness-level self-improvement keeps the foundation model fixed while the surrounding software harness, comprising the control loop, perception workflow, skill library, and memory, remains free to change~\citep{isola2026rua}. This flexibility allows a harness to diagnose its own execution failures, revise its control code, synthesize reusable skills, and accumulate procedural memory through trial and error. By retaining these revisions across attempts~\citep{xiao2026enpire,aspire2026,zhang2026rpent,embodiedevo2026,roborsi2026,seek2026,recursia2026}, such RUAs extend non-parametric self-refinement from language agents to embodied recursive self-improvement (RSI)~\citep{madaan2023selfrefine,shinn2023reflexion,wang2023voyager}.

While existing manipulation and RUA benchmarks have supported the development of robotic agents, they remain limited in their ability to systematically evaluate whether embodied RSI yields competence that transfers beyond the practice environment~\citep{fu2026capx,chen2026robodojo,shen2026embodiedswe,mao2026robotagentbench,wang2026efe,xlang2026robowild,mirros2026embodiverse}, as summarized in \cref{tab:benchmark_comparison}. We identify three key limitations. \textbf{First}, current manipulation and RUA benchmarks mainly compare foundation models or policies under a fixed harness, while each RSI harness and scaling study reports results on its own task suite, base model, observation interface, and budget~\citep{xiao2026enpire,aspire2026,zhang2026rpent,embodiedevo2026,roborsi2026,seek2026,li2026physrsi,wang2026sear}. These differences make cross-harness comparison difficult and outcome differences hard to attribute to the improvement mechanism. \textbf{Second}, repeated practice on a fixed setup can favor solutions tied to that setup. Policies evaluated near their training conditions degrade under visual, object, and physical perturbations~\citep{pumacay2024colosseum,garcia2024gembench,liberopro2025}, and a self-improving harness may likewise memorize workspace coordinates, object dimensions, or robot-specific trajectories. \textbf{Third}, privileged simulator state can substantially inflate measured success~\citep{pakdamansavoji2026opencap}, and test-time reward feedback can do the same, crediting agents for perception and control they do not possess. Measuring embodied RSI therefore requires holding the model fixed, treating the harness as the variable, and separating practice from out-of-distribution testing.

\begin{figure*}[t]
\centering
\includegraphics[width=\textwidth]{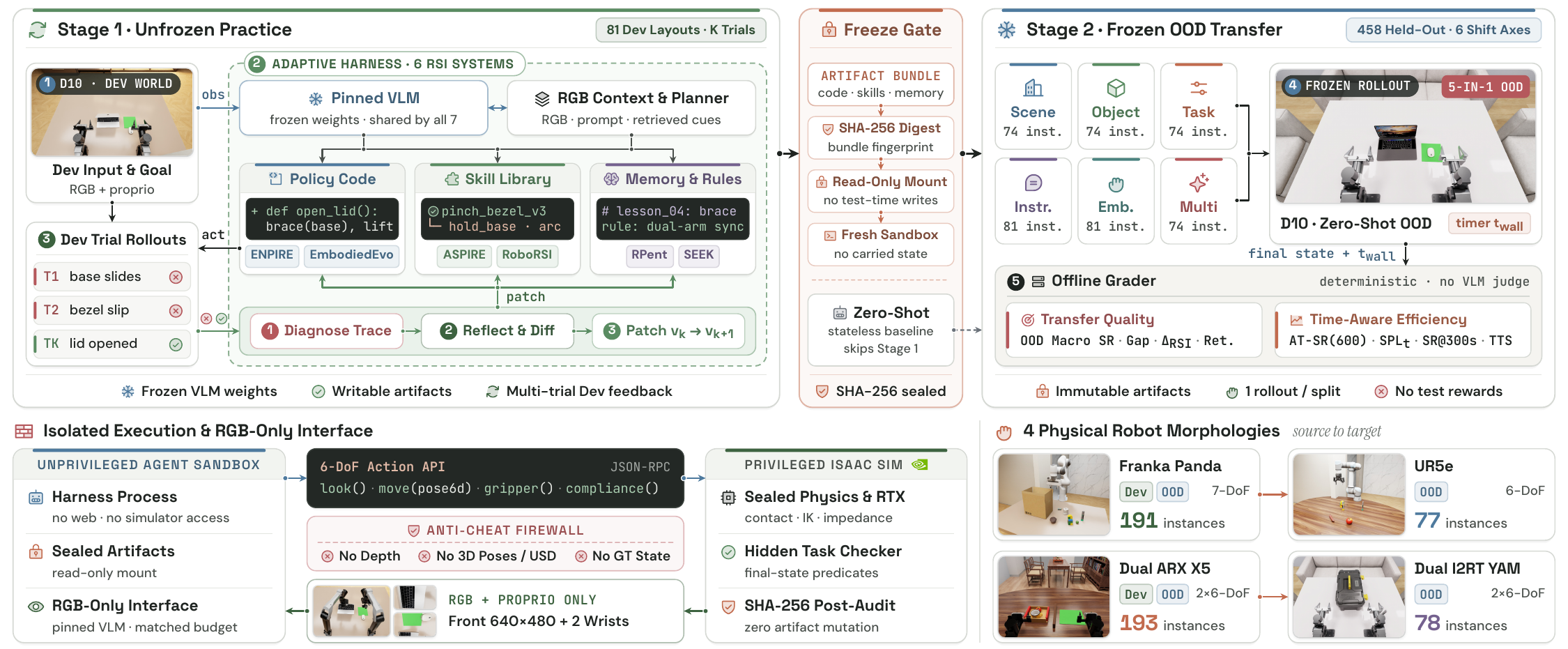}
\caption{\textbf{Evaluation protocol of \rua{}.} Harnesses practice on development tasks, after which their artifacts are frozen and evaluated zero-shot on held-out splits through a shared RGB-only interface.}
\label{fig:protocol}
\end{figure*}

To address these challenges, we introduce \textbf{\rua{}}, a harness-centric benchmark for evaluating the transferability of embodied RSI (\cref{fig:teaser}). \rua{} adopts a two-stage Practice $\rightarrow$ Freeze $\rightarrow$ Transfer protocol that holds the foundation model, RGB-based observation interface, and tool budget fixed across harnesses. In Stage~1, each harness practices on development (Dev) tasks with binary completion feedback under a fixed practice budget, which measures its same-budget fitting capability. In Stage~2, its code, skills, prompts, and memory become read-only and are deployed zero-shot on held-out splits, which measures generalization. Extending existing perturbation designs~\citep{pumacay2024colosseum,garcia2024gembench,liberopro2025} to self-improving harnesses, \rua{} pairs the Dev split of each task family with five single-factor shifts in scene, object, task rule, instruction, and embodiment, plus a compositional split that applies all five at once. Each episode is scored offline through deterministic, trajectory-level physical verification in an isolated environment. To further account for differences in execution efficiency, we complement transfer metrics with time-aware wall-clock scoring that incorporates vision-language model thinking latency.

Our contributions are summarized as follows.
\begin{enumerate}[label=(\arabic*),leftmargin=*,itemsep=2pt,topsep=3pt]
    \item We introduce \rua{}, a harness-centric benchmark for embodied RSI with 539 verified instances organized into 30 contact-rich single-arm and bimanual task families, spanning six capability domains, four robot embodiments, and eight indoor scenes.
    \item We design a Practice $\rightarrow$ Freeze $\rightarrow$ Transfer protocol that yields two complementary signals, where Stage~1 practice on Dev under a fixed budget measures same-budget fitting capability and frozen Stage~2 transfer across six controlled distribution shifts measures generalization, with RGB-only observation, isolated physical verification, and time-aware scoring guarding against leakage and unbounded deliberation.
    \item We evaluate six open-source RSI harnesses and a stateless Zero-Shot baseline on Gemini~4~Neon, GPT-6.3~Astra, and GPT-6-Luna over 4,410 evaluation episodes and 546 controlled ablations. Embodied self-improvement transfers strongly only above a backbone capability threshold, reaching 68.9\% held-out success on GPT-6.3~Astra, yet the winning harness depends on both backbone and latency budget, underscoring the need for frozen, time-aware, per-backbone evaluation.
\end{enumerate}

\begin{figure*}[t]
\centering
\includegraphics[width=\textwidth]{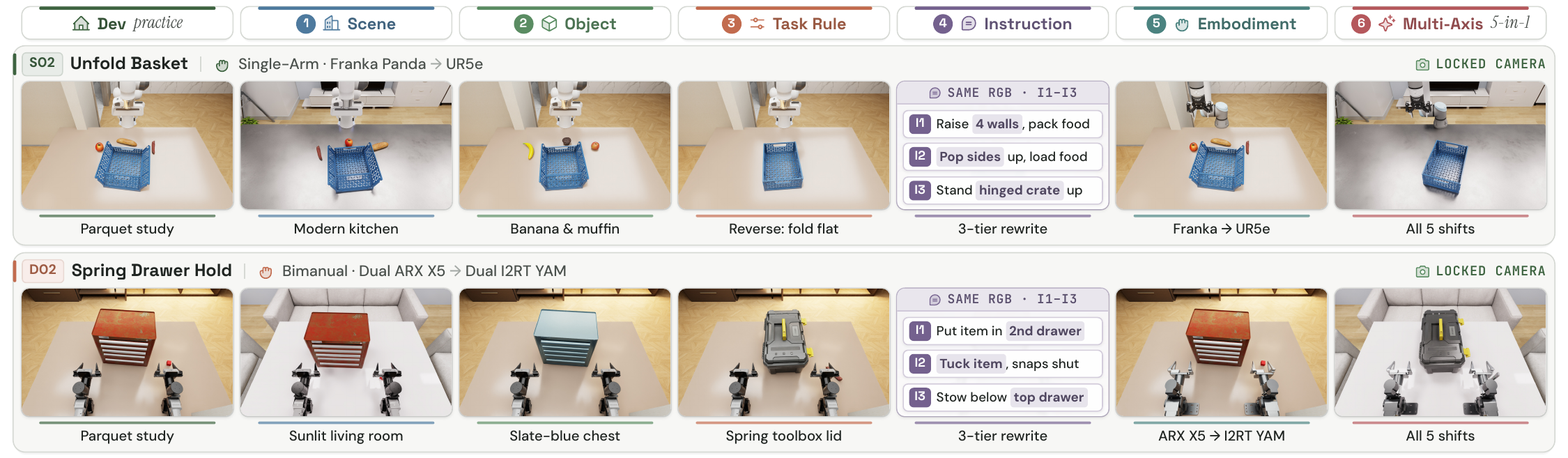}
\caption{\textbf{Example tasks under their development setup and each controlled shift.} Instructions illustrate the three held-out tiers of direct paraphrase, goal-oriented intent, and indirect reference.}
\label{fig:shifts_gallery}
\vspace{12pt}
\end{figure*}

\section{Related Work}
\label{sec:related}

\paragraph{Benchmarks for robotic manipulation and robot-use agents.}
Simulated suites such as RLBench~\citep{james2020rlbench}, Meta-World~\citep{yu2020metaworld}, CALVIN~\citep{mees2022calvin}, LIBERO~\citep{liu2023libero}, BEHAVIOR-1K~\citep{li2023behavior1k}, ManiSkill3~\citep{tao2024maniskill3}, SIMPLER~\citep{li2024simpler}, and RoboTwin~2.0~\citep{chen2025robotwin2} standardize tasks and success criteria for learned manipulation policies, and perturbation benchmarks including The Colosseum~\citep{pumacay2024colosseum}, GemBench~\citep{garcia2024gembench}, and LIBERO-PRO~\citep{liberopro2025} show that in-distribution success overstates robustness once scenes, objects, or physical properties change. A more recent wave of benchmarks targets foundation-model-driven robot agents and policies, including CaP-Bench~\citep{fu2026capx}, RoboDojo~\citep{chen2026robodojo}, EmbodiedSWE~\citep{shen2026embodiedswe}, RobotAgentBench~\citep{mao2026robotagentbench}, Embodied First Exam~\citep{wang2026efe}, RoboWild~\citep{xlang2026robowild}, EmbodiVerse~\citep{mirros2026embodiverse}, RoboMite~\citep{ma2026robomite}, RUABench~\citep{ruabench2026}, and OpenCaP~\citep{pakdamansavoji2026opencap}, which broaden the coverage of tasks, embodiments, and interfaces. Across both lines, however, a fixed policy or harness is scored in a single pass, so none of these benchmarks separates what a system gains from practice from how well the frozen result generalizes. \rua{} fills this gap by combining frozen recursive self-improvement (RSI) transfer, harness-centric comparison under a shared base model, multi-axis controlled shifts, and isolated verification (\cref{tab:benchmark_comparison}).

\paragraph{Self-improving agent harnesses.}
Non-parametric self-improvement was first explored in language and simulation agents. Self-Refine~\citep{madaan2023selfrefine} and Reflexion~\citep{shinn2023reflexion} improve through iterative feedback and episodic memory, Voyager~\citep{wang2023voyager} accumulates a reusable skill library, and Eureka~\citep{ma2023eureka} and DrEureka~\citep{ma2024dreureka} refine model-written reward code in simulation and for sim-to-real transfer. Embodied RSI harnesses carry these ideas to robot control by persisting memory, skills, or code across physical attempts, as in ENPIRE~\citep{xiao2026enpire}, ASPIRE~\citep{aspire2026}, RPent~\citep{zhang2026rpent}, EmbodiedEvo~\citep{embodiedevo2026}, RoboRSI~\citep{roborsi2026}, SEEK~\citep{seek2026}, and related systems~\citep{recursia2026,li2026physrsi,wang2026sear}. Because each of them is evaluated on its own tasks, base models, and practice budgets, their reported gains cannot be compared directly, nor can adaptation during practice be told apart from genuine transfer. \rua{} supplies the shared protocol needed for a fair comparison, with pinned base models, equal practice budgets, frozen artifacts, and six controlled shifts.

\begin{figure*}[t]
\centering
\includegraphics[width=\textwidth]{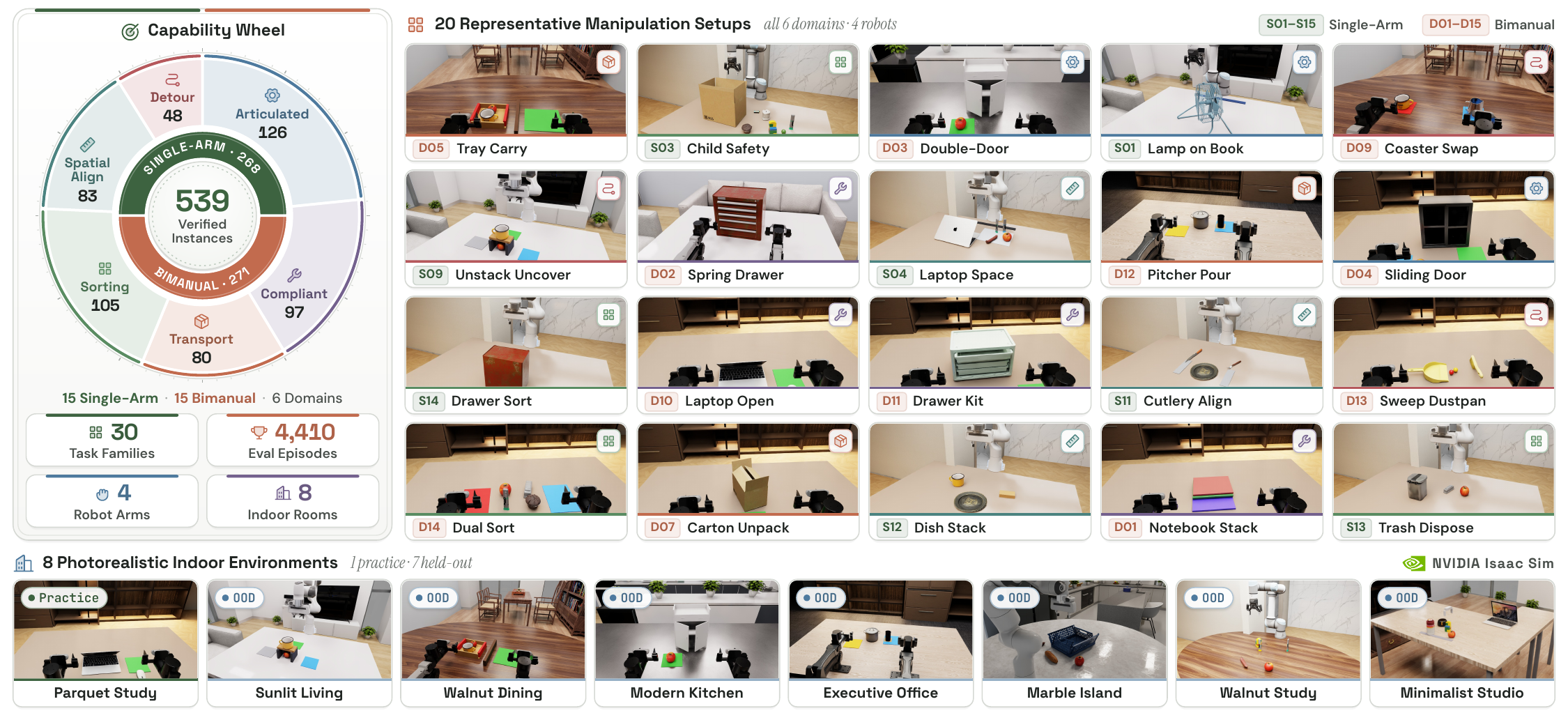}
\caption{\textbf{Capability domains, representative task setups, and indoor scenes of \rua{}.} One scene is reserved for practice and seven are held out.}
\label{fig:suite_scenes}
\vspace{8pt}
\end{figure*}

\section{\rua{}}
\label{sec:benchmark}

\rua{} asks two questions of every harness, namely how well it fits the development tasks under a fixed practice budget and how well the frozen result of that practice generalizes. This section describes the evaluation paradigm, the controlled distribution shifts, the task suite, and the interface through which agents are observed and scored.

\subsection{The Practice, Freeze, and Transfer Paradigm}
\label{sec:paradigm}

Evaluation proceeds in two stages separated by a freeze (\cref{fig:protocol}), and each stage supplies one axis of the evaluation. In \textbf{Stage~1 (Practice)}, a harness receives a fixed practice budget of $K$ rollouts on the development (Dev) practice layouts of each task family and may update its persistent state after every rollout. Because the budget is identical across harnesses, performance on Dev measures same-budget fitting capability, that is, how much each harness masters from equal experience. Its code, skills, prompts, and memory are then frozen. In \textbf{Stage~2 (Transfer)}, the frozen harness performs a single rollout on each Dev and out-of-distribution (OOD) evaluation instance with no further updates, and its success across the six held-out shifts measures generalization. The Stage~2 held-out OOD instances are strictly disjoint from all Stage~1 practice layouts, and the full split allocation is detailed in Appendix~\ref{app:isolation}.

\subsection{Distribution Shifts}
\label{sec:shifts}

Each task family is instantiated under a Dev condition and six held-out shifts that follow the perturbation taxonomies of prior work~\citep{pumacay2024colosseum,garcia2024gembench,liberopro2025,wang2026efe,mirros2026embodiverse}, as illustrated in \cref{fig:shifts_gallery}: (1)~\textbf{Scene} moves the task to an unseen indoor scene, (2)~\textbf{Object} replaces the manipulated objects with unseen ones, (3)~\textbf{Task Rule} changes the goal condition or its constraints, (4)~\textbf{Instruction} rewrites the command at three tiers of linguistic variation, (5)~\textbf{Embodiment} executes the task on an unseen robot, and (6)~\textbf{Compositional} applies all five shifts at once. In total, the benchmark contains 81 Dev and 458 held-out instances across the six shifts, with 74 each for Scene, Object, Task Rule, and Compositional and 81 each for Instruction and Embodiment.

\subsection{Tasks, Scenes, and Embodiments}
\label{sec:tasks}

\rua{} comprises 539 verified instances organized into 30 task families, of which 15 are single-arm (268 instances) and 15 are bimanual (271 instances), all running in physics-based simulation~\citep{mittal2023orbit}. \cref{fig:suite_scenes} illustrates the suite, and Appendix~\ref{app:tasks} gives the full catalog. The families span six capability domains, from articulated-object and compliant manipulation to sorting, spatial alignment, transport, and detour or occlusion handling, and are staged in eight indoor scenes, of which one is used for Dev and seven are held out. Single-arm families practice on a Franka Panda and transfer to a UR5e, while bimanual families practice on a Dual ARX X5 and transfer to a Dual I2RT YAM. Every instance is verified for physical stability and for feasibility under a scripted oracle on its assigned robot.

\subsection{Agent Interface and Scoring}
\label{sec:interface}

All harnesses interact with the simulator through a single interface. Observations are RGB-only, consisting of a front camera and wrist cameras with their intrinsics and extrinsics, together with proprioception. Neither depth nor privileged simulator state is exposed, which avoids the state-based score inflation reported in prior work~\citep{pakdamansavoji2026opencap}. Actions are issued as end-effector commands, and the interface resolves robot-specific kinematics internally, so the same frozen artifacts can be executed on a new embodiment without modification.

Success is decided offline by deterministic final-state predicates combined with trajectory-level physical validity checks, which reject 7.6\% of the raw final-state passes on GPT-6.3~Astra and Gemini~4~Neon as physically invalid (Appendix~\ref{app:stats}). To keep evaluation instances, predicates, and simulator state out of reach, each harness runs in an isolated sandbox that exposes only this interface, and its frozen artifacts are hashed and mounted read-only throughout Stage~2 (Appendix~\ref{app:isolation}).

\section{Experimental Setup}
\label{sec:setup}

\subsection{Harnesses}
\label{sec:harnesses}

We evaluate seven harnesses under the same interface. \textbf{\mbox{Zero-Shot}} ($h_0$) keeps no persistent state and receives no practice, and serves as the reference point for all improvement metrics. The six adaptive harnesses are open-source recursive self-improvement systems that differ in what they persist across attempts. Two of them are memory-based, namely \textbf{\mbox{RPent}}~\citep{zhang2026rpent}, which performs memory-guided primitive recovery, and \textbf{\mbox{SEEK}}~\citep{seek2026}, which retains executable procedures and structured rules. The other four revise code or skills. \textbf{\mbox{ENPIRE}}~\citep{xiao2026enpire} refines policies under regression checks, \textbf{\mbox{ASPIRE}}~\citep{aspire2026} discovers and verifies modular skills, \textbf{\mbox{EmbodiedEvo}}~\citep{embodiedevo2026} pairs dual-system code evolution with failure lessons, and \textbf{\mbox{RoboRSI}}~\citep{roborsi2026} refines hierarchical multi-agent skill trees. Each harness is evaluated as an end-to-end system with all perception inference charged to its episode wall-clock time, and the per-harness artifacts are summarized in \cref{tab:harnesses} in Appendix~\ref{app:isolation}.

\subsection{Base Models and Protocol}
\label{sec:models}

Every harness is run on three pinned base models (backbones), Gemini~4~Neon, GPT-6.3~Astra, and GPT-6-Luna, at matched medium reasoning effort with fast decoding disabled. From the 539 verified instances we evaluate one canonical instance per task family and condition, which gives 210 episodes per harness across 30 development (Dev) and 180 out-of-distribution (OOD) instances, 1,470 per model, and 4,410 overall. The remaining 329 instances provide 51 additional Dev practice layouts and a hidden pool of 278 OOD instances reserved against leaderboard overfitting. We set the Stage~1 practice budget to $K = 6$ Dev rollouts per task family and stop practice early once a harness passes two distinct Dev seeds. Each Stage~2 rollout is capped at 35 end-effector steps and a per-model wall-clock ceiling (\cref{tab:stage1_timeout_audit} in Appendix~\ref{app:stats}).

\begin{table*}[t]
\centering
\scriptsize
\setlength{\tabcolsep}{3.4pt}
\renewcommand{\arraystretch}{1.12}
\resizebox{\textwidth}{!}{%
\begin{tabular}{lccccccccccccc}
\toprule
\multirow{2}{*}{\textbf{Harness}} & \bannerw{1}{Dev} & \bannerw{5}{Single-Axis Shifts} & \banners{1}{Compositional} & \bannerd{6}{OOD Summary \& Time-Aware} \\
 & \textbf{SR} & \textbf{Scene} & \textbf{Object} & \textbf{Rule} & \textbf{Instr.} & \textbf{Emb.} & \textbf{SR} & \textbf{OOD Macro} & \textbf{OOD Score} & $\mathbf{AT\text{-}SR}$ & $\mathbf{SPL}_{t}$ & \textbf{Gap} & $\drsi$ \\
\midrule
\secrow{14}{Gemini 4 Neon}
Zero-Shot   & 23.3 & 33.3 & 20.0 & 26.7 & 20.0 & 30.0 & 16.7 & 24.4 & 32.3 & 6.5 & 8.8 & \textminus 1.1 & \zval \\
RPent       & 43.3 & 43.3 & 36.7 & 33.3 & \secbest{53.3} & 43.3 & \secbest{36.7} & 41.1 & 49.7 & 15.4 & 17.5 & 2.2 & 16.7 \\
ENPIRE      & \secbest{50.0} & \best{53.3} & \best{50.0} & 40.0 & \best{63.3} & \best{56.7} & 26.7 & \best{48.3} & \best{58.1} & \best{19.8} & \best{24.2} & 1.7 & \best{23.9} \\
ASPIRE      & 26.7 & 30.0 & 23.3 & 13.3 & 30.0 & 13.3 & \zval & 18.3 & 26.4 & 8.5 & 9.6 & 8.3 & \textminus 6.1 \\
EmbodiedEvo & \best{53.3} & 36.7 & 36.7 & \best{50.0} & 46.7 & \secbest{53.3} & \secbest{36.7} & 43.3 & 53.1 & \secbest{17.6} & \secbest{21.3} & 10.0 & 18.9 \\
RoboRSI     & 46.7 & \secbest{50.0} & \secbest{40.0} & \secbest{43.3} & 50.0 & 50.0 & \best{43.3} & \secbest{46.1} & \secbest{55.1} & 8.5 & 14.6 & 0.6 & \secbest{21.7} \\
SEEK        & 20.0 & 13.3 & 6.7 & 6.7 & 30.0 & 16.7 & 3.3 & 12.8 & 23.8 & 2.2 & 4.1 & 7.2 & \textminus 11.7 \\
\midrule
\secrow{14}{GPT-6.3 Astra}
Zero-Shot   & 13.3 & 13.3 & 13.3 & 20.0 & 6.7 & 10.0 & 16.7 & 13.3 & 21.3 & 10.9 & 13.1 & \zval & \zval \\
RPent       & \secbest{73.3} & \secbest{80.0} & \best{66.7} & \best{60.0} & 66.7 & \secbest{70.0} & \best{60.0} & \secbest{67.2} & \secbest{73.3} & \best{46.5} & \best{55.1} & 6.1 & \secbest{53.9} \\
ENPIRE      & 63.3 & 63.3 & 50.0 & 53.3 & \secbest{70.0} & 63.3 & 40.0 & 56.7 & 62.3 & 36.2 & 40.0 & 6.7 & 43.3 \\
ASPIRE      & 40.0 & 43.3 & 33.3 & 40.0 & 46.7 & 33.3 & 26.7 & 37.2 & 44.3 & 21.6 & 23.0 & 2.8 & 23.9 \\
EmbodiedEvo & \best{76.7} & \best{83.3} & \secbest{63.3} & \secbest{56.7} & \best{76.7} & \best{73.3} & \best{60.0} & \best{68.9} & \best{76.6} & \secbest{42.3} & \secbest{48.4} & 7.8 & \best{55.6} \\
RoboRSI     & 63.3 & 63.3 & 43.3 & 40.0 & 60.0 & 56.7 & 36.7 & 50.0 & 57.4 & 8.5 & 16.1 & 13.3 & 36.7 \\
SEEK        & 33.3 & 20.0 & 16.7 & 23.3 & 36.7 & 16.7 & 10.0 & 20.6 & 29.9 & 15.8 & 18.3 & 12.8 & 7.2 \\
\midrule
\secrow{14}{GPT-6-Luna}
Zero-Shot   & \zval & \zval & \zval & \best{3.3} & \zval & \best{6.7} & \zval & \secbest{1.7} & \secbest{3.5} & \best{1.2} & \best{1.4} & \textminus 1.7 & \zval \\
RPent       & \secbest{3.3} & \zval & \zval & \best{3.3} & \zval & \zval & \zval & 0.6 & 1.7 & 0.4 & 0.5 & 2.8 & \textminus 1.1 \\
ENPIRE      & \zval & \zval & \zval & \zval & \best{3.3} & \zval & \zval & 0.6 & 2.4 & 0.3 & 0.4 & \textminus 0.6 & \textminus 1.1 \\
ASPIRE      & \best{6.7} & \zval & \zval & \zval & \zval & \zval & \zval & \zval & 2.3 & \zval & \zval & 6.7 & \textminus 1.7 \\
EmbodiedEvo & \secbest{3.3} & \best{3.3} & \zval & \best{3.3} & \zval & \secbest{3.3} & \best{3.3} & \best{2.2} & \best{7.3} & \secbest{0.7} & \secbest{0.8} & 1.1 & \best{0.6} \\
RoboRSI     & \zval & \zval & \zval & \zval & \zval & \zval & \zval & \zval & 1.4 & \zval & \zval & \zval & \textminus 1.7 \\
SEEK        & \zval & \zval & \zval & \zval & \zval & \zval & \zval & \zval & \zval & \zval & \zval & \zval & \textminus 1.7 \\
\bottomrule
\end{tabular}%
}
\caption{\textbf{Main results on \rua{}.} Success rates (\%) of seven harnesses on three base models, with 210 episodes per harness. OOD Macro, OOD Score, $\mathrm{AT\text{-}SR}(600)$, and $\mathrm{SPL}_{t}$ are computed over the 180 held-out episodes, and Gap and $\drsi$ are in percentage points. \textbf{Bold} and \underline{underlined} values mark the best and second-best nonzero results per backbone.}
\label{tab:main_leaderboard}
\end{table*}

\subsection{Metrics}
\label{sec:metrics}

\paragraph{Transfer accuracy and self-improvement.}
Let $\mathrm{SR}_a(h)$ denote the Stage~2 success rate of harness $h$ over the 30 task families under condition $a$, where $a$ is either Dev or one of the six shifts. The primary held-out score is $\mathrm{SR}_{\mathrm{OOD}}(h)$, the macro-average of $\mathrm{SR}_a(h)$ over the six shifts, labeled OOD Macro in the tables. The overfit gap $\mathrm{SR}_{\mathrm{Dev}}(h) - \mathrm{SR}_{\mathrm{OOD}}(h)$ and the retention ratio $\mathrm{SR}_{\mathrm{OOD}}(h) / \mathrm{SR}_{\mathrm{Dev}}(h)$ quantify how much Dev performance survives the shifts. The net self-improvement gain $\drsi(h) = \mathrm{SR}_{\mathrm{OOD}}(h) - \mathrm{SR}_{\mathrm{OOD}}(h_0)$ measures the benefit of a harness over the Zero-Shot baseline $h_0$, and the $K{=}0$ ablations in \cref{sec:res_ablations} separate the effect of practice from that of the scaffold. The OOD Score additionally credits partial progress by averaging deterministic sub-goal completion scores (0--100) over the 180 OOD episodes.

\paragraph{Time-aware evaluation.}
Robot-use agents trade deliberation time for success~\citep{ruabench2026}. For each episode with binary success $s$ and end-to-end wall-clock time $t$, which covers vision-language model reasoning, perception, tool calls, and simulation, we compute
\begin{align}
\mathrm{AT\text{-}SR}(T) &= s \cdot \max\bigl(0,\; 1 - t/T\bigr), \label{eq:atsr}\\
\mathrm{SPL}_t &= s \cdot T_{\mathrm{ref}} \,/\, \max\bigl(T_{\mathrm{ref}},\; t\bigr), \label{eq:splt}
\end{align}
both averaged over episodes and reported on a 0--100 scale. The anytime score $\mathrm{AT\text{-}SR}(T)$ decays linearly to zero at the deadline $T$, set to $600$\,s by default and $300$\,s in the strict setting, and $\mathrm{SPL}_t$ adapts success weighted by path length (SPL)~\citep{anderson2018evaluation} to time with a reference duration $T_{\mathrm{ref}}$ of 120\,s for single-arm and 180\,s for bimanual tasks. We also report $\mathrm{SR}@t$, the success rate achieved within $t$ seconds, and the time-to-success $\mathrm{TTS}$, the total wall-clock time spent per successful episode.

\begin{figure*}[t]
\centering
\includegraphics[width=\textwidth]{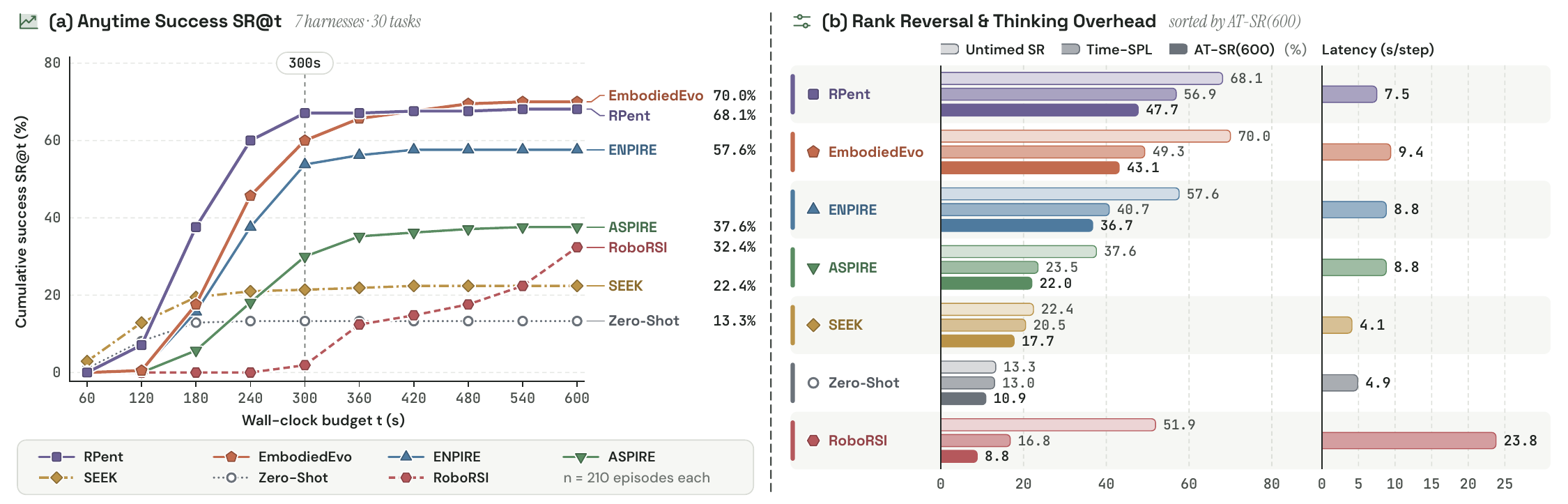}
\caption{\textbf{Time-aware evaluation on GPT-6.3~Astra.} (a) Cumulative success $\mathrm{SR}@t$ over wall-clock deadlines. (b) Untimed success, time-aware scores, and per-step latency of all seven harnesses. Results on Gemini~4~Neon appear in \cref{tab:time_metrics}.}
\label{fig:time_analysis}
\end{figure*}

\section{Results and Analysis}
\label{sec:results}

\cref{tab:main_leaderboard} reports the main results over the 4,410 evaluation episodes. Confidence intervals, significance tests, and secondary breakdowns are provided in Appendix~\ref{app:stats}, and the full ablation table in Appendix~\ref{app:ablations}.

\subsection{Main Results Across Backbones and Harnesses}
\label{sec:res_main}

We read \cref{tab:main_leaderboard} along two axes, with development (Dev) success measuring same-budget fitting capability and out-of-distribution (OOD) success measuring generalization. Practice improves both on capable backbones, although not uniformly. On GPT-6.3~Astra, every adaptive harness outperforms Zero-Shot, and the two leaders, EmbodiedEvo and RPent, improve held-out success by more than fifty points over the stateless baseline, with EmbodiedEvo reaching 68.9\%. These two harnesses are statistically indistinguishable from each other but clearly ahead of ENPIRE and RoboRSI, and they fit Dev best while retaining roughly 90\% of that success under shift, so most of what they learn is not tied to the practice layouts. Harness design nonetheless matters as much as practice itself. With the model, interface, and budget held fixed, SEEK trails the leaders by a wide margin and loses more than a third of its Dev success under shift. On GPT-6-Luna, by contrast, no harness exceeds 2.2\% held-out success and practice brings no measurable benefit, suggesting that embodied recursive self-improvement requires a minimum level of backbone capability before a harness has anything reliable to consolidate.

The harness ranking does not carry over between the capable backbones. Gemini~4~Neon starts from a stronger Zero-Shot baseline than GPT-6.3~Astra but reaches a lower practiced ceiling, and its leader is ENPIRE at 48.3\%, followed closely by RoboRSI, EmbodiedEvo, and RPent, whose differences are within statistical noise (\cref{tab:pairwise_sig}). The audit in \cref{tab:stage1_timeout_audit} points to two mechanisms. On Gemini~4~Neon, the unconstrained code evolution of EmbodiedEvo produces skills roughly four times longer than on GPT-6.3~Astra that begin to hardcode workspace coordinates, and its Stage~1 mastery falls accordingly, whereas the regression-gated refinement of ENPIRE keeps mastery high on both models. On GPT-6.3~Astra, the tighter wall-clock ceiling cuts off nearly a third of RoboRSI's long reflective episodes. SEEK and ASPIRE even fall below Zero-Shot on Gemini~4~Neon, significantly so for SEEK, and often exhaust the 35-step cap on held-out failures, so a self-improving scaffold can become a liability when its procedures do not suit the driving model. Transfer is also strongly conditional on the outcome of practice. For the top harnesses, families solved on Dev succeed in at least 70\% of their held-out episodes, compared with fewer than half for families failed on Dev (\cref{tab:bootstrap_audit}), a contrast that reflects both retained skills and shared task difficulty.

\begin{figure*}[t]
\centering
\includegraphics[width=\textwidth]{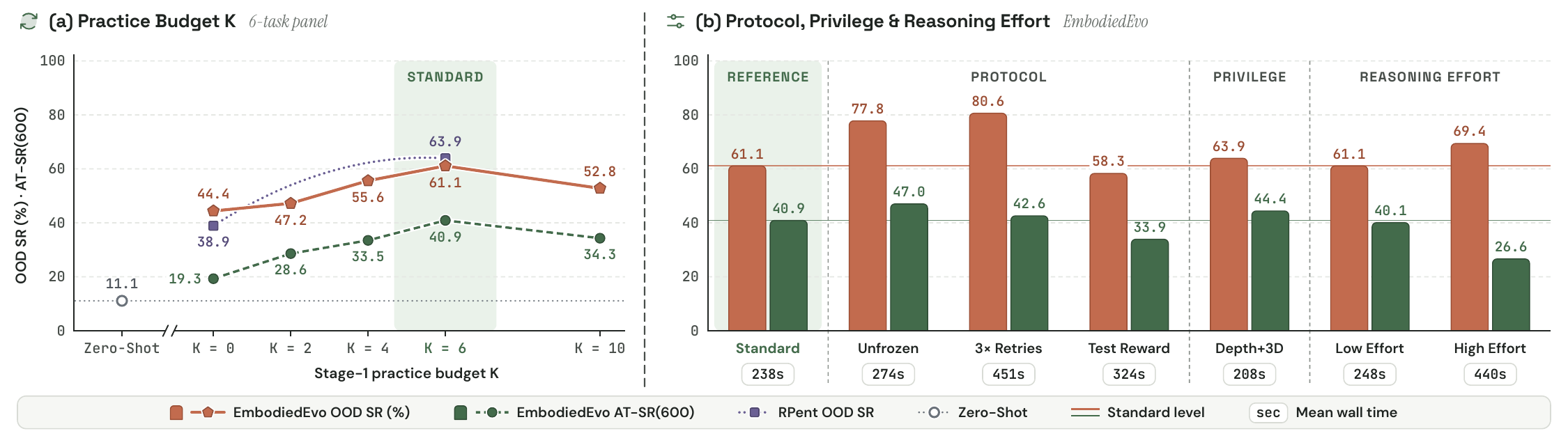}
\caption{\textbf{Controlled ablations on GPT-6.3~Astra.} (a) Held-out success and anytime score as a function of the practice budget $K$ for EmbodiedEvo, with the $K{=}0$ and $K{=}6$ endpoints for RPent. (b) Protocol, privilege, and reasoning-effort controls on EmbodiedEvo, separated by vertical dashed lines, under untimed and anytime scoring with mean wall time. Full results appear in \cref{tab:ablations_full}.}
\label{fig:ablations}
\end{figure*}

\subsection{Perturbation Axes and Bimanual Scaling}
\label{sec:res_axes}

The six shifts differ sharply in difficulty (\cref{tab:main_leaderboard}), with Scene, Instruction, and Embodiment the most forgiving. On GPT-6.3~Astra, EmbodiedEvo and RPent still succeed in at least 80\% of unseen scenes, and the leading harnesses on both capable backbones lose little or nothing when moved from the Franka Panda and Dual ARX~X5 to the UR5e and Dual I2RT YAM, which suggests that artifacts written against the unified end-effector interface are largely embodiment-agnostic. The canonical Instruction episodes, however, use only direct paraphrases, the mildest of the three tiers. Object and Task Rule shifts are markedly harder, plausibly because they invalidate the object-specific grasp geometry and goal-specific procedures that practice tends to store. Consistent with multi-perturbation benchmarks~\citep{pumacay2024colosseum}, these difficulties compound under the Compositional split, which is the lowest or tied-lowest axis for five of the six adaptive harnesses on GPT-6.3~Astra and nearly eliminates the successes of ASPIRE and SEEK on Gemini~4~Neon.

The split between single-arm and bimanual families in \cref{tab:arm_split} separates the harnesses into two groups. Zero-Shot loses more than ten points on bimanual families on both capable backbones, and ASPIRE declines similarly, as does SEEK on GPT-6.3~Astra, since two-arm coordination multiplies the steps and constraints that an unstructured or brittle controller must get right. Harnesses that consolidate structured multi-step artifacts move in the opposite direction. EmbodiedEvo and RoboRSI are markedly stronger on bimanual than on single-arm families on both backbones, with EmbodiedEvo reaching 78.9\% on GPT-6.3~Astra, and ENPIRE shows the same pattern on Gemini~4~Neon. Part of this gain reflects domain composition rather than coordination, since the compliant and transport domains where these harnesses excel are entirely bimanual (\cref{tab:domain_breakdown}).

\subsection{Time-Aware Evaluation and Latency Trade-Offs}
\label{sec:res_diagnostics}

Untimed success hides large differences in time to success (\cref{fig:time_analysis,tab:time_metrics}). On GPT-6.3~Astra, RPent trails EmbodiedEvo slightly in untimed success yet leads every time-aware metric, as its memory-guided recoveries finish about a minute sooner on average. At the three-minute mark RPent has already solved more than twice as many episodes as EmbodiedEvo, and it collects nearly all of its eventual successes within five minutes. This reversal at the top is suggestive rather than conclusive at our sample size (paired tests in Appendix~\ref{app:stats}), but it shows that the preferred harness depends on whether deliberation time is charged. On Gemini~4~Neon, where nearly every harness runs more slowly, ENPIRE leads both untimed accuracy and the primary anytime score.

Heavy reflection is penalized most under time-aware scoring. RoboRSI is competitive on untimed success but averages more than ten minutes per episode on both backbones, so it succeeds in fewer than 2\% of its episodes within five minutes and ranks last on the anytime score on GPT-6.3~Astra, behind even Zero-Shot. Per-step latency further separates cheap control from guided control. On the same backbone, the lightweight SEEK and Zero-Shot act several times faster per step than RoboRSI, which is enough for SEEK to overtake RoboRSI on the anytime score with less than half of its untimed success. On Gemini~4~Neon, however, unguided Zero-Shot is slower per step than every adaptive harness except RoboRSI, apparently because it must deliberate from scratch without learned priors. Compact skills and retrieval cues acquired through practice can therefore improve accuracy and deployment speed together.

\subsection{Protocol and Budget Ablations}
\label{sec:res_ablations}

We run controlled ablations with GPT-6.3~Astra on a balanced six-family panel (three single-arm and three bimanual families, 42 episodes per condition) whose harness ranking closely tracks that of the full suite. \cref{fig:ablations} summarizes the results, and \cref{tab:ablations_full} lists every condition. Since $\drsi$ compares a practiced harness with a bare model, we first separate practice from the scaffold. An unpracticed EmbodiedEvo ($K{=}0$) already outperforms Zero-Shot by a wide margin, so much of its advantage comes from the cold-start scaffold alone. Practice then adds a distinct gain, as moving from $K{=}0$ to $K{=}6$ raises held-out accuracy by about seventeen points to 61.1\%, cuts mean episode time by more than a third, and more than doubles the anytime score. The memory-based RPent shows an even larger gain in the same comparison, so practice-driven transfer is not specific to code-based harnesses, while extending the budget to $K{=}10$ brings no further improvement, supporting $K{=}6$ as a practical cap.

The same panel shows why the controls of the protocol are necessary. Leaving the artifacts of EmbodiedEvo writable during Stage~2, or granting three attempts per instance, raises untimed held-out accuracy by seventeen to nineteen points, so results without a freeze or with retries overstate what a harness has consolidated. Anytime scoring is robust to retries, because retry time accumulates and the anytime score stays nearly flat, whereas live binary rewards at test time saturate Dev without improving held-out success. Observability matters most where practice is absent. Privileged 3D object poses nearly double the held-out success of Zero-Shot, whereas simulator depth and poses leave practiced EmbodiedEvo almost unchanged, as it still fails contact-sensitive sweeping that coarse poses cannot solve. Finally, high Stage~2 reasoning effort buys several points of untimed accuracy over medium at nearly twice the episode time, lowering the anytime score by about a third, while low effort matches medium, making medium a sensible default. With 36 held-out episodes per condition, these comparisons are consistent in direction but carry wide confidence intervals (Appendix~\ref{app:ablations}).

\section{Discussion and Conclusion}
\label{sec:conclusion}

Our results carry three implications for embodied recursive self-improvement. First, the harness is a first-order factor, since harness choice alone moves held-out success by tens of points on a fixed backbone, yet its effect is conditional on the model, so harnesses should be evaluated per backbone rather than ranked once. Second, practice gains are genuine but easy to overstate, as test-time writes and retries inflate untimed scores unless artifacts are frozen and attempts limited. Third, untimed accuracy and deployment latency diverge, with reflection-heavy and high-effort configurations that look competitive on success rate falling behind once time is charged, so both views should be reported. \rua{} is limited to simulated tabletop manipulation with two source-to-target embodiment pairs, without real hardware or mobile manipulation. Extending the protocol to physical workcells~\citep{chen2026robodojo}, deformable objects, and lifelong cross-task practice~\citep{liu2023libero,ma2026robomite} is left to future work.

In conclusion, we introduced \textbf{\rua{}}, a harness-centric benchmark that measures whether robot-use agents improve through practice and whether those improvements survive a freeze, distribution shift, and time constraints. Across seven harnesses and three foundation models, embodied self-improvement depends jointly on harness design, backbone capability, and evaluation protocol. We hope that \rua{} will serve as a controlled basis for developing and comparing future self-improving robot agents.

\FloatBarrier
\section*{Impact Statement}

This paper presents a simulation benchmark intended to advance the measurement of self-improving robot-use agents. Agents that modify their own skills and memory raise safety and oversight concerns in physical deployment, and \rua{} is designed to make such behavior measurable under frozen, audited evaluation before it reaches real hardware.

\bibliography{references}

\begin{thebibliography}{53}
\providecommand{\natexlab}[1]{#1}
\providecommand{\url}[1]{\texttt{#1}}
\expandafter\ifx\csname urlstyle\endcsname\relax
  \providecommand{\doi}[1]{doi: #1}\else
  \providecommand{\doi}{doi: \begingroup \urlstyle{rm}\Url}\fi

\bibitem[Ahn et~al.(2022)Ahn, Brohan, Brown, Chebotar, Cortes, David, Finn, Fu, Gopalakrishnan, Hausman, et~al.]{ahn2022saycan}
Ahn, M., Brohan, A., Brown, N., Chebotar, Y., Cortes, O., David, B., Finn, C., Fu, C., Gopalakrishnan, K., Hausman, K., et~al.
\newblock Do as i can, not as i say: Grounding language in robotic affordances.
\newblock In \emph{Conference on Robot Learning (CoRL)}, 2022.

\bibitem[Anderson et~al.(2018)Anderson, Chang, Chaplot, Dosovitskiy, Gupta, Koltun, Kosecka, Malik, Mottaghi, Savva, and Zamir]{anderson2018evaluation}
Anderson, P., Chang, A., Chaplot, D.~S., Dosovitskiy, A., Gupta, S., Koltun, V., Kosecka, J., Malik, J., Mottaghi, R., Savva, M., and Zamir, A.~R.
\newblock On evaluation of embodied navigation agents.
\newblock \emph{arXiv preprint arXiv:1807.06757}, 2018.

\bibitem[Chen et~al.(2025)Chen, Chen, Chen, Cai, Liu, Liang, Li, Lin, Ge, Gu, Tian, Wang, and Luo]{chen2025robotwin2}
Chen, T., Chen, Z., Chen, B., Cai, Z., Liu, Y., Liang, Q., Li, Z., Lin, X., Ge, Y., Gu, Z., Tian, W., Wang, Y., and Luo, P.
\newblock {RoboTwin 2.0}: A scalable data generator and benchmark with strong domain randomization for robust bimanual robotic manipulation.
\newblock \emph{arXiv preprint arXiv:2506.18088}, 2025.

\bibitem[Chen et~al.(2026{\natexlab{a}})]{chen2026robodojo}
Chen, T. et~al.
\newblock {RoboDojo}: A unified sim-and-real benchmark for comprehensive evaluation of generalist robot manipulation policies.
\newblock \emph{arXiv preprint arXiv:2607.04434}, 2026{\natexlab{a}}.

\bibitem[Chen et~al.(2026{\natexlab{b}})]{recursia2026}
Chen, Y. et~al.
\newblock Learning to compose: Recursive self-improvement of shared executable stacks for zero-shot long-horizon robot manipulation.
\newblock \emph{arXiv preprint arXiv:2610.24464}, 2026{\natexlab{b}}.

\bibitem[Cheng et~al.(2026)]{cheng2026gptpolicy}
Cheng, D. et~al.
\newblock In-context robot learning with {VLM} agents.
\newblock \emph{arXiv preprint arXiv:2609.19138}, 2026.

\bibitem[Fu et~al.(2026)Fu, Yu, El-Refai, Kou, et~al.]{fu2026capx}
Fu, L., Yu, J., El-Refai, K., Kou, E., et~al.
\newblock {CaP-X}: A framework for benchmarking and improving coding agents for robot manipulation.
\newblock In \emph{International Conference on Machine Learning (ICML)}, 2026.
\newblock arXiv:2603.22435.

\bibitem[Gao et~al.(2026)]{gao2026hexashell}
Gao, H. et~al.
\newblock {HexaShell}: A universal harness for robot coding agents in simulation and the real world.
\newblock \emph{arXiv preprint arXiv:2610.23479}, 2026.

\bibitem[Garcia et~al.(2025)Garcia, Chen, and Schmid]{garcia2024gembench}
Garcia, R., Chen, S., and Schmid, C.
\newblock Towards generalizable vision-language robotic manipulation: A benchmark and {LLM}-guided 3d policy.
\newblock In \emph{IEEE International Conference on Robotics and Automation (ICRA)}, 2025.

\bibitem[Guan et~al.(2026)]{seek2026}
Guan, Z. et~al.
\newblock {SEEK}: Self-evolution through execution knowledge for agentic robot manipulation.
\newblock \emph{arXiv preprint arXiv:2611.33915}, 2026.

\bibitem[Guo et~al.(2026)]{guo2026fastrua}
Guo, Y. et~al.
\newblock {Fast-RUA}: Post-training a real-time robot-use agent.
\newblock \emph{arXiv preprint arXiv:2612.06021}, 2026.

\bibitem[Huang et~al.(2022)Huang, Xia, Xiao, Chan, Liang, Florence, Zeng, Tompson, Mordatch, Chebotar, Sermanet, Brown, Jackson, Luu, Levine, Hausman, and Ichter]{huang2022inner}
Huang, W., Xia, F., Xiao, T., Chan, H., Liang, J., Florence, P., Zeng, A., Tompson, J., Mordatch, I., Chebotar, Y., Sermanet, P., Brown, N., Jackson, T., Luu, L., Levine, S., Hausman, K., and Ichter, B.
\newblock Inner monologue: Embodied reasoning through planning with language models.
\newblock In \emph{Conference on Robot Learning (CoRL)}, 2022.

\bibitem[Huang et~al.(2023)Huang, Wang, Zhang, Li, Wu, and Fei-Fei]{huang2023voxposer}
Huang, W., Wang, C., Zhang, R., Li, Y., Wu, J., and Fei-Fei, L.
\newblock {VoxPoser}: Composable 3d value maps for robotic manipulation with language models.
\newblock In \emph{Conference on Robot Learning (CoRL)}, 2023.

\bibitem[Huang et~al.(2024)Huang, Wang, Li, Zhang, and Fei-Fei]{huang2024rekep}
Huang, W., Wang, C., Li, Y., Zhang, R., and Fei-Fei, L.
\newblock {ReKep}: Spatio-temporal reasoning of relational keypoint constraints for robotic manipulation.
\newblock In \emph{Conference on Robot Learning (CoRL)}, 2024.

\bibitem[Isola(2026)]{isola2026rua}
Isola, P.
\newblock Robot-use agents.
\newblock \url{https://web.mit.edu/phillipi/www/writing/robot-use-agents.html}, 2026.

\bibitem[James et~al.(2020)James, Ma, Arrojo, and Davison]{james2020rlbench}
James, S., Ma, Z., Arrojo, D.~R., and Davison, A.~J.
\newblock {RLBench}: The robot learning benchmark \& learning environment.
\newblock \emph{IEEE Robotics and Automation Letters (RA-L)}, 5\penalty0 (2):\penalty0 3019--3026, 2020.

\bibitem[Kirillov et~al.(2023)Kirillov, Mintun, Ravi, Mao, Rolland, Gustafson, Xiao, Whitehead, Berg, Lo, Doll{\'a}r, and Girshick]{kirillov2023sam}
Kirillov, A., Mintun, E., Ravi, N., Mao, H., Rolland, C., Gustafson, L., Xiao, T., Whitehead, S., Berg, A.~C., Lo, W.-Y., Doll{\'a}r, P., and Girshick, R.
\newblock Segment anything.
\newblock In \emph{IEEE/CVF International Conference on Computer Vision (ICCV)}, 2023.

\bibitem[Li et~al.(2022)Li, Zhang, Wong, Gokmen, Srivastava, Mart{\'\i}n-Mart{\'\i}n, Wang, Levine, Lingelbach, Sun, Anvari, Hwang, Sharma, Aydin, Bansal, Hunter, Kim, Lou, Matthews, Villa-Renteria, Tang, Tang, Xia, Savarese, Gweon, Liu, Wu, and Fei-Fei]{li2023behavior1k}
Li, C., Zhang, R., Wong, J., Gokmen, C., Srivastava, S., Mart{\'\i}n-Mart{\'\i}n, R., Wang, C., Levine, G., Lingelbach, M., Sun, J., Anvari, M., Hwang, M., Sharma, M., Aydin, A., Bansal, D., Hunter, S., Kim, K.-Y., Lou, A., Matthews, C.~R., Villa-Renteria, I., Tang, J.~H., Tang, C., Xia, F., Savarese, S., Gweon, H., Liu, C.~K., Wu, J., and Fei-Fei, L.
\newblock {BEHAVIOR-1K}: A human-centered, embodied {AI} benchmark with 1,000 everyday activities and realistic simulation.
\newblock In \emph{Conference on Robot Learning (CoRL)}, 2022.

\bibitem[Li et~al.(2026{\natexlab{a}})]{mirros2026embodiverse}
Li, C. et~al.
\newblock {EmbodiVerse}: Benchmarking general physical intelligence for open-world embodiments.
\newblock \emph{arXiv preprint arXiv:2612.04362}, 2026{\natexlab{a}}.

\bibitem[Li et~al.(2026{\natexlab{b}})]{embodiedevo2026}
Li, W. et~al.
\newblock {EmbodiedEvo}: Self-evolving coding agent for physical intelligence.
\newblock \emph{arXiv preprint arXiv:2610.18867}, 2026{\natexlab{b}}.

\bibitem[Li et~al.(2024)Li, Hsu, Gu, Pertsch, Mees, Walke, Fu, Lunawat, Sieh, Kirmani, Levine, Wu, Finn, Su, Vuong, and Xiao]{li2024simpler}
Li, X., Hsu, K., Gu, J., Pertsch, K., Mees, O., Walke, H.~R., Fu, C., Lunawat, I., Sieh, I., Kirmani, S., Levine, S., Wu, J., Finn, C., Su, H., Vuong, Q., and Xiao, T.
\newblock Evaluating real-world robot manipulation policies in simulation.
\newblock In \emph{Conference on Robot Learning (CoRL)}, 2024.

\bibitem[Li et~al.(2026{\natexlab{c}})Li, Yu, Zhang, Niu, Qi, Zheng, Chen, Liu, Zhang, Wang, and Yi]{li2026physrsi}
Li, Z., Yu, J., Zhang, J., Niu, L., Qi, Z., Zheng, J., Chen, X., Liu, D., Zhang, Y., Wang, H., and Yi, L.
\newblock Where is physical {RSI} capability from? an observational scaling law of {LLM}-as-policy.
\newblock \emph{arXiv preprint arXiv:2610.26848}, 2026{\natexlab{c}}.

\bibitem[Liang et~al.(2023)Liang, Huang, Xia, Xu, Hausman, Ichter, Florence, and Zeng]{liang2023cap}
Liang, J., Huang, W., Xia, F., Xu, P., Hausman, K., Ichter, B., Florence, P., and Zeng, A.
\newblock Code as policies: Language model programs for embodied control.
\newblock In \emph{IEEE International Conference on Robotics and Automation (ICRA)}, 2023.

\bibitem[Liu et~al.(2023)Liu, Zhu, Gao, Feng, Liu, Zhu, and Stone]{liu2023libero}
Liu, B., Zhu, Y., Gao, C., Feng, Y., Liu, Q., Zhu, Y., and Stone, P.
\newblock {LIBERO}: Benchmarking knowledge transfer for lifelong robot learning.
\newblock In \emph{Advances in Neural Information Processing Systems (NeurIPS)}, 2023.

\bibitem[Liu et~al.(2024)Liu, Fang, Abbeel, and Levine]{liu2024moka}
Liu, F., Fang, K., Abbeel, P., and Levine, S.
\newblock {MOKA}: Open-world robotic manipulation through mark-based visual prompting.
\newblock In \emph{Robotics: Science and Systems (RSS)}, 2024.

\bibitem[Lu et~al.(2026)]{aspire2026}
Lu, R. et~al.
\newblock {ASPIRE}: Agentic {/Skills} discovery for robotics.
\newblock \emph{arXiv preprint arXiv:2607.00272}, 2026.

\bibitem[Ma et~al.(2026)]{ma2026robomite}
Ma, S. et~al.
\newblock {RoboMite}: Benchmarking agentic robots in multi-turn manipulation with cross-task dependencies.
\newblock \emph{arXiv preprint arXiv:2611.37041}, 2026.

\bibitem[Ma et~al.(2024{\natexlab{a}})Ma, Liang, Wang, Huang, Bastani, Jayaraman, Zhu, Fan, and Anandkumar]{ma2023eureka}
Ma, Y.~J., Liang, W., Wang, G., Huang, D.-A., Bastani, O., Jayaraman, D., Zhu, Y., Fan, L., and Anandkumar, A.
\newblock {Eureka}: Human-level reward design via coding large language models.
\newblock In \emph{International Conference on Learning Representations (ICLR)}, 2024{\natexlab{a}}.

\bibitem[Ma et~al.(2024{\natexlab{b}})Ma, Liang, Wang, Wang, Zhu, Fan, Bastani, and Jayaraman]{ma2024dreureka}
Ma, Y.~J., Liang, W., Wang, H.-J., Wang, S., Zhu, Y., Fan, L., Bastani, O., and Jayaraman, D.
\newblock {DrEureka}: Language model guided sim-to-real transfer.
\newblock In \emph{Robotics: Science and Systems (RSS)}, 2024{\natexlab{b}}.

\bibitem[Madaan et~al.(2023)Madaan, Tandon, Gupta, Hallinan, Gao, Wiegreffe, Alon, Dziri, Prabhumoye, Yang, Gupta, Majumder, Hermann, Welleck, Yazdanbakhsh, and Clark]{madaan2023selfrefine}
Madaan, A., Tandon, N., Gupta, P., Hallinan, S., Gao, L., Wiegreffe, S., Alon, U., Dziri, N., Prabhumoye, S., Yang, Y., Gupta, S., Majumder, B.~P., Hermann, K., Welleck, S., Yazdanbakhsh, A., and Clark, P.
\newblock {Self-Refine}: Iterative refinement with self-feedback.
\newblock In \emph{Advances in Neural Information Processing Systems (NeurIPS)}, 2023.

\bibitem[Mao et~al.(2026)]{mao2026robotagentbench}
Mao, L. et~al.
\newblock {RobotAgentBench}: Towards open-world robot autonomy.
\newblock \emph{arXiv preprint arXiv:2610.34649}, 2026.

\bibitem[Mees et~al.(2022)Mees, Hermann, Rosete-Beas, and Burgard]{mees2022calvin}
Mees, O., Hermann, L., Rosete-Beas, E., and Burgard, W.
\newblock {CALVIN}: A benchmark for language-conditioned policy learning for long-horizon robot manipulation tasks.
\newblock \emph{IEEE Robotics and Automation Letters (RA-L)}, 7\penalty0 (3):\penalty0 7327--7334, 2022.

\bibitem[Mittal et~al.(2023)Mittal, Yu, Yu, Liu, Rudin, Hoeller, Yuan, Singh, Guo, Mazhar, Mandlekar, Babich, State, Hutter, and Garg]{mittal2023orbit}
Mittal, M., Yu, C., Yu, Q., Liu, J., Rudin, N., Hoeller, D., Yuan, J.~L., Singh, R., Guo, Y., Mazhar, H., Mandlekar, A., Babich, B., State, G., Hutter, M., and Garg, A.
\newblock {Orbit}: A unified simulation framework for interactive robot learning environments.
\newblock \emph{IEEE Robotics and Automation Letters (RA-L)}, 8\penalty0 (6):\penalty0 3740--3747, 2023.

\bibitem[Pakdamansavoji(2026)]{pakdamansavoji2026opencap}
Pakdamansavoji, S.
\newblock What does the success rate hide? auditing open-weight code-as-policy benchmarks for deployment.
\newblock \emph{arXiv preprint arXiv:2612.02930}, 2026.

\bibitem[Pumacay et~al.(2024)Pumacay, Singh, Duan, Krishna, Thomason, and Fox]{pumacay2024colosseum}
Pumacay, W., Singh, I., Duan, J., Krishna, R., Thomason, J., and Fox, D.
\newblock The colosseum: A benchmark for evaluating generalization for robotic manipulation.
\newblock In \emph{Robotics: Science and Systems (RSS)}, 2024.

\bibitem[{RUABench Contributors}(2026)]{ruabench2026}
{RUABench Contributors}.
\newblock {RUABench}: A time-sensitive, cross-embodiment robotic manipulation benchmark.
\newblock \url{https://github.com/RLinf/RUABench}, 2026.

\bibitem[Shen et~al.(2026)Shen, You, Liu, et~al.]{shen2026embodiedswe}
Shen, Z., You, H., Liu, Y., et~al.
\newblock {EmbodiedSWE}: Coding agents for long horizon dexterous robotics.
\newblock \emph{arXiv preprint arXiv:2609.27308}, 2026.

\bibitem[Shinn et~al.(2023)Shinn, Cassano, Gopinath, Narasimhan, and Yao]{shinn2023reflexion}
Shinn, N., Cassano, F., Gopinath, A., Narasimhan, K., and Yao, S.
\newblock {Reflexion}: Language agents with verbal reinforcement learning.
\newblock In \emph{Advances in Neural Information Processing Systems (NeurIPS)}, 2023.

\bibitem[Si et~al.(2026{\natexlab{a}})]{si2026pyruacoder}
Si, R. et~al.
\newblock {PyRUA-Coder 1.0}: Towards a real-time open-world robot-use agent.
\newblock \emph{arXiv preprint arXiv:2612.17172}, 2026{\natexlab{a}}.

\bibitem[Si et~al.(2026{\natexlab{b}})]{si2026pyrualean}
Si, R. et~al.
\newblock Fewer tokens, better action: {GPT-6 Astra} robot agents with 14\% higher success rate but 65\% fewer tokens.
\newblock \emph{arXiv preprint arXiv:2610.01939}, 2026{\natexlab{b}}.

\bibitem[Tang et~al.(2026)]{tang2026pear}
Tang, J. et~al.
\newblock Training reasoning models in simulation to natively use real robots.
\newblock \emph{arXiv preprint arXiv:2611.18562}, 2026.

\bibitem[Tao et~al.(2024)Tao, Xiang, Shukla, Qin, Hinrichsen, Yuan, Bao, Lin, Liu, Chan, Gao, Li, Mu, Xiao, Gurha, Huang, Calandra, Chen, Luo, and Su]{tao2024maniskill3}
Tao, S., Xiang, F., Shukla, A., Qin, Y., Hinrichsen, X., Yuan, X., Bao, C., Lin, X., Liu, Y., Chan, T.-k., Gao, Y., Li, X., Mu, T., Xiao, N., Gurha, A., Huang, Z., Calandra, R., Chen, R., Luo, S., and Su, H.
\newblock {ManiSkill3}: {GPU} parallelized robotics simulation and rendering for generalizable embodied {AI}.
\newblock \emph{arXiv preprint arXiv:2410.00425}, 2024.

\bibitem[Wang et~al.(2024)Wang, Xie, Jiang, Mandlekar, Xiao, Zhu, Fan, and Anandkumar]{wang2023voyager}
Wang, G., Xie, Y., Jiang, Y., Mandlekar, A., Xiao, C., Zhu, Y., Fan, L., and Anandkumar, A.
\newblock {Voyager}: An open-ended embodied agent with large language models.
\newblock \emph{Transactions on Machine Learning Research (TMLR)}, 2024.
\newblock arXiv:2305.16291.

\bibitem[Wang et~al.(2026{\natexlab{a}})]{wang2026efe}
Wang, K. et~al.
\newblock Embodied first exam.
\newblock \emph{arXiv preprint arXiv:2611.12177}, 2026{\natexlab{a}}.

\bibitem[Wang et~al.(2026{\natexlab{b}})Wang, Li, Wang, Zhang, Cui, Tang, Buch, and Xu]{wang2026sear}
Wang, X., Li, B., Wang, H., Zhang, L., Cui, A.~Y., Tang, Z., Buch, S., and Xu, D.
\newblock {SEAR}: Self-evolving agentic robotics.
\newblock \emph{arXiv preprint arXiv:2610.18792}, 2026{\natexlab{b}}.

\bibitem[Wen et~al.(2026)]{roborsi2026}
Wen, Z. et~al.
\newblock {RoboRSI}: Stable, efficient, and reusable robot self-evolution in complex real-world environments.
\newblock \emph{arXiv preprint arXiv:2610.12424}, 2026.

\bibitem[Xiao et~al.(2026)]{xiao2026enpire}
Xiao, W. et~al.
\newblock {ENPIRE}: Agentic robot policy self-improvement in the real world.
\newblock \emph{arXiv preprint arXiv:2606.19980}, 2026.

\bibitem[{XLANG Lab}(2026)]{xlang2026robowild}
{XLANG Lab}.
\newblock {ROBOWILD}: Can frontier models generalize to robot use in the wild?
\newblock \url{https://robowild.xlang.ai}, 2026.

\bibitem[Yang et~al.(2024)Yang, Kang, Huang, Xu, Feng, and Zhao]{yang2024depthanything}
Yang, L., Kang, B., Huang, Z., Xu, X., Feng, J., and Zhao, H.
\newblock Depth anything: Unleashing the power of large-scale unlabeled data.
\newblock In \emph{IEEE/CVF Conference on Computer Vision and Pattern Recognition (CVPR)}, 2024.

\bibitem[Yu et~al.(2020)Yu, Quillen, He, Julian, Hausman, Finn, and Levine]{yu2020metaworld}
Yu, T., Quillen, D., He, Z., Julian, R., Hausman, K., Finn, C., and Levine, S.
\newblock {Meta-World}: A benchmark and evaluation for multi-task and meta reinforcement learning.
\newblock In \emph{Conference on Robot Learning (CoRL)}, 2020.

\bibitem[Yuan et~al.(2026)]{yuan2026unirobotagent}
Yuan, J. et~al.
\newblock Democratizing robot-use agents: A unified harness with open models.
\newblock \emph{arXiv preprint arXiv:2611.01560}, 2026.

\bibitem[Zhang et~al.(2026)]{zhang2026rpent}
Zhang, Y. et~al.
\newblock Harness {VLA}: Steering frozen {VLAs} into reliable manipulation primitives via memory-guided agents.
\newblock \emph{arXiv preprint arXiv:2607.08448}, 2026.

\bibitem[Zhou et~al.(2025)]{liberopro2025}
Zhou, X. et~al.
\newblock {LIBERO-PRO}: Towards robust and fair evaluation of vision-language-action models beyond memorization.
\newblock \emph{arXiv preprint arXiv:2510.03827}, 2025.

\end{thebibliography}
\bibliographystyle{icml2027}

\newpage
\appendix
\onecolumn
\numberwithin{table}{section}

\section{Task Suite Summary}
\label{app:tasks}

\cref{tab:task_catalog} lists the 30 task families of \rua{} with their capability domains, verified instance counts, and objectives.
Across the suite, the Articulated domain accounts for 126 instances, Sorting for 105, Compliant for 97, Spatial Alignment for 83, Transport for 80, and Detour/Occlusion for 48.

\begin{table}[!ht]
\apptable
\begin{tabularx}{\textwidth}{cllc>{\raggedright\arraybackslash}X}
\toprule
\textbf{ID} & \textbf{Task Family} & \textbf{Domain} & \textbf{Inst.} & \textbf{Objective} \\
\midrule
\secrow{5}{Single-arm suite: Franka Panda $\rightarrow$ UR5e (15 families, 268 instances)}
S01 & Lamp on Book           & Articulated       & 21 & Aim the desk lamp at the book (rule shift: orient a table fan) \\
S02 & Unfold Basket          & Articulated       & 21 & Unfold the collapsible basket walls and clear the interior \\
S03 & Child Safety Sorting   & Sorting           & 21 & Place hazardous items in the carton and close its flaps \\
S04 & Laptop Workspace       & Spatial Alignment & 21 & Reposition the laptop to face the user and clear the workspace \\
S05 & Restore Goal Photo     & Spatial Alignment & 21 & Restore object poses to match a front reference photo \\
S06 & Pencils by Card        & Sorting           & 21 & Arrange pencils by the color card (rule shift: ordered block tower) \\
S07 & Shelf Book Insert      & Spatial Alignment & 10 & Insert the book upright into a narrow shelf bay \\
S08 & Detour Board Push      & Detour/Occlusion  & 7  & Push the board around an obstacle (rule shift: add a fragile barrier) \\
S09 & Unstack \& Uncover     & Detour/Occlusion  & 10 & Unstack objects to uncover the target (rule shift: reversed stack order) \\
S10 & Breadbox Storage       & Articulated       & 21 & Store an item in the breadbox (rule shift: retrieve around an obstacle) \\
S11 & Cutlery Alignment      & Spatial Alignment & 21 & Align the utensils on the placemat \\
S12 & Graduated Dish Stack   & Spatial Alignment & 10 & Stack dishes concentrically in size order and transfer the plate \\
S13 & Trash Bin Disposal     & Sorting           & 21 & Sort and discard items through the swing lid of the bin \\
S14 & Multi-Drawer Sorting   & Sorting           & 21 & Open the appropriate drawers and sort items by category \\
S15 & Toolbox Unlatch        & Articulated       & 21 & Release the latches in sequence and open the toolbox lid \\
\midrule
\secrow{5}{Bimanual suite: Dual ARX X5 $\rightarrow$ Dual I2RT YAM (15 families, 271 instances)}
D01 & Notebook from Stack    & Compliant         & 21 & Hold the upper stack while extracting the bottom notebook \\
D02 & Spring Drawer Hold     & Compliant         & 21 & Hold the self-closing drawer open (rule shift: hinged toolbox lid) \\
D03 & Double-Door Cabinet    & Articulated       & 21 & Store an item in the twin-door cabinet (rule shift: retrieve an item) \\
D04 & Sliding-Door Cabinet   & Articulated       & 21 & Open the sliding doors and retrieve the interior item \\
D05 & Bimanual Tray Carry    & Transport         & 21 & Carry the tray level over a barrier (rule shift: stockpot and lid lift) \\
D06 & Sleeve Slide Extract   & Compliant         & 13 & Stabilize the sleeve and slide the inner object out along its axis \\
D07 & Carton Unpack          & Transport         & 7  & Hold the carton flaps open while removing the interior item \\
D08 & Bimanual Handover      & Transport         & 21 & Hand the object from the left gripper to the right gripper \\
D09 & Coaster Swap           & Detour/Occlusion  & 21 & Swap the objects on the two coasters with crossing reaches \\
D10 & Laptop Stabilize Open  & Compliant         & 21 & Stabilize the laptop base with one arm while raising the screen \\
D11 & Drawer Kit Packing     & Compliant         & 21 & Stabilize the drawer kit and pack the required items \\
D12 & Pitcher Pour           & Transport         & 10 & Stabilize the cup while pouring from the pitcher \\
D13 & Sweep into Dustpan     & Detour/Occlusion  & 10 & Hold the dustpan flush and sweep the debris into it \\
D14 & Dual-Bin Sorting       & Sorting           & 21 & Sort objects concurrently into the left and right semantic bins \\
D15 & Long-Bar Reorient      & Transport         & 21 & Grasp both ends of the long bar and reorient it \\
\bottomrule
\end{tabularx}
\caption{\textbf{The 30 task families of \rua{}.} Instance counts cover development (Dev) and the six held-out splits, and IDs match \cref{fig:shifts_gallery,fig:suite_scenes}.}
\label{tab:task_catalog}
\end{table}

\clearpage
\section{Implementation Details and Evaluation Isolation}
\label{app:isolation}

\paragraph{Simulation and split allocation.}
All tasks run in NVIDIA Isaac Sim~\citep{mittal2023orbit}, with scenes, robots, and objects authored as OpenUSD assets. The simulator models rigid-body contact and joint limits. End-effector targets are mapped to joint commands by inverse kinematics, and contact compliance is regulated by impedance control. Every instance is verified in two steps, a physics settling pass that checks for unintended penetration or motion and a scripted oracle rollout that confirms that the goal state can be reached. Of the 539 verified instances, 191 use the Franka Panda, 77 the UR5e, 193 the Dual ARX X5, and 78 the Dual I2RT YAM. The leaderboard evaluates one canonical instance per task family and split, which gives 30 development (Dev) and 180 out-of-distribution (OOD) episodes per harness. The other 329 instances supply 51 additional Dev layouts for Stage~1 practice and a hidden pool of 278 OOD instances that we hold back against leaderboard overfitting. The two seven-instance families, S08 and D07, have a single Dev instance, which is therefore shared between practice and Dev evaluation. For the Instruction shift, all 30 canonical instances use the direct-paraphrase tier, while the goal-oriented and indirect-reference tiers (28 and 23 instances) belong to the hidden pool.

\paragraph{Observation and action interface.}
A harness receives the task instruction (with a reference image where the task calls for one), a $640\times480$ RGB stream from the front camera, RGB streams from the wrist cameras, the intrinsic and extrinsic parameters of every camera, and joint proprioception. It never receives simulator-generated depth, segmentation masks, or object poses, with the privileged-observation ablation in \cref{tab:ablations_full} as the only exception. Five of the adaptive harnesses (RPent, ENPIRE, RoboRSI, ASPIRE, and SEEK) additionally call a shared perception server that offers open-vocabulary segmentation with SAM~3.1~\citep{kirillov2023sam}, calibrated monocular and multi-view depth with Depth Anything~3~\citep{yang2024depthanything}, and six-degree-of-freedom (6-DoF) grasp proposals with GraspGenX, all computed from the permitted RGB streams. EmbodiedEvo and Zero-Shot work from raw RGB and the camera calibration alone. We evaluate each harness as a complete system with its native perception pipeline and charge all perception inference to the wall-clock time of the episode. Harnesses with access to the server appear at both the top and the bottom of the leaderboard, so access by itself does not explain the ranking. On all four embodiments, actions go through the same Python tool interface, which provides 6-DoF end-effector pose targets, gripper width, impedance gains, and a retraction primitive. Robot-specific kinematics are resolved inside the interface, which is what allows frozen artifacts to run on a new robot unchanged.

\paragraph{Sandbox isolation and artifact freezing.}
Harnesses execute arbitrary Python during both practice and deployment, so the agent process is kept apart from the simulator. Every episode starts in a fresh sandboxed workspace with no web access and no state carried over from other tasks. Simulator internals, scene files, and grading predicates live in a separate privileged process, which the agent can reach only through a narrow JSON-RPC channel that exposes the observation and action interface above. Before Stage~2, all Stage~1 artifacts are hashed with SHA-256 and mounted read-only, and after each episode the evaluator recomputes the hashes and compares them with the recorded values, so that any persistent modification is detected. \cref{tab:harnesses} summarizes the improvement mechanism, frozen artifact, and perception tools of each harness. Documentation and leaderboard updates are posted on the project page (\url{https://xwzhang221.github.io/RUA-Arena/}).

\begin{table}[!ht]
\apptable
\begin{tabular*}{\textwidth}{@{\hspace{\tabcolsep}\extracolsep{\fill}}llll}
\toprule
\textbf{Harness} & \textbf{RSI Mechanism} & \textbf{Frozen Artifact} & \textbf{Perception} \\
\midrule
Zero-Shot   & None (stateless baseline)    & None                        & Raw RGB and camera calibration \\
RPent       & Memory-guided recovery       & Episodic execution memory   & SAM~3.1, Depth Anything~3 \\
ENPIRE      & Iterative policy refinement  & Policy and helper routines  & SAM~3.1, Depth Anything~3, GraspGenX \\
ASPIRE      & Verified skill discovery     & Modular skill library       & SAM~3.1, Depth Anything~3, GraspGenX \\
EmbodiedEvo & Dual-system code evolution   & Skills and failure lessons  & Raw RGB and camera calibration \\
RoboRSI     & Top-down skill refinement    & Hierarchical skill trees    & SAM~3.1, Depth Anything~3, GraspGenX \\
SEEK        & Procedure refinement         & Procedures and rules        & SAM~3.1 \\
\bottomrule
\end{tabular*}
\caption{\textbf{The seven harnesses evaluated in \rua{}.} All share the same pinned base models, RGB streams, step limit, and wall-clock budget.}
\label{tab:harnesses}
\end{table}

\clearpage
\section{Additional Quantitative Results and Diagnostics}
\label{app:stats}

This appendix collects the supplementary results behind the analysis in \cref{sec:results}. \cref{tab:arm_split,tab:time_metrics,tab:domain_breakdown} break the leaderboard down by arm count, wall-clock time, and capability domain, while \cref{tab:bootstrap_audit,tab:stage1_timeout_audit,tab:pairwise_sig} cover reliability and verification, the use of practice and time budgets, and paired significance tests. Apart from \cref{tab:arm_split}, we restrict attention to Gemini~4~Neon and GPT-6.3~Astra, since GPT-6-Luna succeeds too rarely to support a finer analysis.

\paragraph{Breakdowns by arm count, time, and domain.}
\cref{tab:arm_split} separates held-out success on the 15 single-arm families from that on the 15 bimanual families, each of which contributes 90 held-out episodes per harness. \cref{tab:time_metrics} extends the time-aware analysis of \cref{fig:time_analysis} to both capable backbones, here over all 210 episodes per harness. Wall-clock time covers model reasoning, perception, tool calls, and simulation, and because the two model providers serve at different speeds, times should be compared within a backbone only. Restricting the table to the 180 held-out episodes does not change the order of the leading harnesses on either backbone. \cref{tab:domain_breakdown} reports held-out success by capability domain, where Articulated comprises six families, Detour/Occlusion four, and each remaining domain five.

\begin{table}[!ht]
\apptable
\begin{tabularx}{\textwidth}{lYYYYYY}
\toprule
\multirow{2}{*}{\textbf{Harness}} & \banners{2}{Gemini 4 Neon} & \banners{2}{GPT-6.3 Astra} & \banners{2}{GPT-6-Luna} \\
 & \textbf{Single-Arm} & \textbf{Bimanual} & \textbf{Single-Arm} & \textbf{Bimanual} & \textbf{Single-Arm} & \textbf{Bimanual} \\
\midrule
Zero-Shot   & 30.0 & 18.9 & 18.9 & 7.8 & \secbest{1.1} & \best{2.2} \\
RPent       & \best{41.1} & 41.1 & \best{65.6} & \secbest{68.9} & \secbest{1.1} & \zval \\
ENPIRE      & \secbest{38.9} & \best{57.8} & 57.8 & 55.6 & \zval & 1.1 \\
ASPIRE      & 23.3 & 13.3 & 42.2 & 32.2 & \zval & \zval \\
EmbodiedEvo & \secbest{38.9} & 47.8 & \secbest{58.9} & \best{78.9} & \best{2.2} & \best{2.2} \\
RoboRSI     & \secbest{38.9} & \secbest{53.3} & 37.8 & 62.2 & \zval & \zval \\
SEEK        & 11.1 & 14.4 & 31.1 & 10.0 & \zval & \zval \\
\bottomrule
\end{tabularx}
\caption{\textbf{Held-out success (\%) on single-arm and bimanual task families.} \textbf{Bold} and \underline{underlined} values mark the best and second-best nonzero results per backbone.}
\label{tab:arm_split}
\end{table}

\begin{table}[!ht]
\apptable
\begin{tabularx}{\textwidth}{lZ{.85}Z{.9}Z{.8}Z{.9}Z{1}Z{1}Z{1.35}Z{1.35}Z{.85}}
\toprule
\multirow{2}{*}{\textbf{Harness}} & \bannerw{1}{Untimed} & \bannerw{3}{Latency} & \banners{2}{Success by Deadline} & \bannerd{3}{Time-Aware Scores} \\
 & \textbf{SR (\%)} & \textbf{Wall (s)} & \textbf{s/step} & \textbf{TTS (s)} & \textbf{SR@240s} & \textbf{SR@300s} & \textbf{AT-SR(300)} & \textbf{AT-SR(600)} & $\mathbf{SPL}_{t}$ \\
\midrule
\secrow{10}{GPT-6.3 Astra}
RPent       & \secbest{68.1} & 192.7 & 7.5 & \best{283} & \best{60.0} & \best{67.1} & \best{27.8} & \best{47.7} & \best{56.9} \\
EmbodiedEvo & \best{70.0} & 255.5 & 9.4 & \secbest{365} & \secbest{45.7} & \secbest{60.0} & \secbest{18.6} & \secbest{43.1} & \secbest{49.3} \\
ENPIRE      & 57.6 & 223.7 & 8.8 & 388 & 37.6 & 53.8 & 16.3 & 36.7 & 40.7 \\
ASPIRE      & 37.6 & 278.5 & 8.8 & 740 & 18.1 & 30.0 & 7.8 & 22.0 & 23.5 \\
SEEK        & 22.4 & \best{137.5} & \best{4.1} & 614 & 21.0 & 21.4 & 13.2 & 17.7 & 20.5 \\
Zero-Shot   & 13.3 & \secbest{148.3} & \secbest{4.9} & 1,112 & 13.3 & 13.3 & 8.4 & 10.9 & 13.0 \\
RoboRSI     & 51.9 & 609.9 & 23.8 & 1,175 & \zval & 1.9 & 0.1 & 8.8 & 16.8 \\
\midrule
\secrow{10}{Gemini 4 Neon}
ENPIRE      & \best{48.6} & \best{424.5} & \secbest{15.3} & \best{874} & \best{10.5} & \best{19.5} & \secbest{4.6} & \best{20.3} & \best{24.6} \\
EmbodiedEvo & 44.8 & 454.7 & 15.8 & \secbest{1,016} & \best{10.5} & \secbest{17.6} & \best{5.3} & \secbest{19.2} & \secbest{23.0} \\
RPent       & 41.4 & \secbest{450.8} & 16.0 & 1,088 & 2.9 & 11.9 & 1.9 & 16.1 & 18.2 \\
ASPIRE      & 19.5 & 472.3 & \best{14.4} & 2,419 & 6.7 & 9.5 & 3.0 & 9.3 & 10.5 \\
RoboRSI     & \secbest{46.2} & 607.0 & 22.3 & 1,314 & \zval & 0.5 & \zval & 8.8 & 14.7 \\
Zero-Shot   & 24.3 & 608.0 & 19.9 & 2,503 & 1.9 & 5.7 & 1.1 & 6.8 & 8.8 \\
SEEK        & 13.8 & 606.6 & 17.8 & 4,393 & 1.0 & 2.9 & 0.4 & 3.0 & 4.9 \\
\bottomrule
\end{tabularx}
\caption{\textbf{Time-aware results over all 210 episodes per harness, sorted by $\mathrm{AT\text{-}SR}(600)$.} \textbf{Bold} and \underline{underlined} values mark the best and second-best nonzero results per backbone.}
\label{tab:time_metrics}
\end{table}

\paragraph{Reliability and verification.}
Each headline number rests on 30 task families, so we estimate its uncertainty with a bootstrap that resamples families (10,000 resamples). The resulting 95\% intervals on held-out success have half-widths of roughly 6 to 12 points, which is why we treat gaps of a few points between neighboring harnesses as ties. \cref{tab:bootstrap_audit} lists the retention ratio of each harness together with its held-out success on the families that it did and did not solve on development (Dev) tasks. The table also records the outcome of trajectory-level verification. Of the 1,271 episodes on Gemini~4~Neon and GPT-6.3~Astra that satisfied the final-state predicates, the trajectory monitor rejected 96 (7.6\%) as physically invalid, typically because the gripper became entangled with or pushed into a fixture, a fixture drifted or spun too far, a lid clipped through its latch, or an object left the table. The remaining 1,175 passes all have complete monitor logs. GPT-6-Luna was run before continuous monitoring was in place, and none of its 13 passes was overturned when they were checked afterwards.

\begin{table}[!ht]
\apptable
\begin{tabularx}{\textwidth}{lYYYYYY}
\toprule
\multirow{2}{*}{\textbf{Harness}} & \bannerw{2}{Transfer (\%)} & \banners{2}{OOD SR by Dev Outcome (\%)} & \bannerw{2}{Final-State Passes} \\
 & \textbf{OOD SR} & \textbf{Retention} & \textbf{Dev Pass} & \textbf{Dev Fail} & \textbf{Verified} & \textbf{Rejected} \\
\midrule
\secrow{7}{Gemini 4 Neon}
Zero-Shot   & 24.4 & 104.8 & 64.3 & 12.3 & 51  & 8 \\
RPent       & 41.1 & 94.9  & 65.4 & 22.5 & 87  & 7 \\
ENPIRE      & 48.3 & 96.7  & 70.0 & 26.7 & 102 & 6 \\
ASPIRE      & 18.3 & 68.8  & 50.0 & 6.8  & 41  & 3 \\
EmbodiedEvo & 43.3 & 81.3  & 58.3 & 26.2 & 94  & 9 \\
RoboRSI     & 46.1 & 98.8  & 72.6 & 22.9 & 97  & 8 \\
SEEK        & 12.8 & 63.9  & 22.2 & 10.4 & 29  & 14 \\
\midrule
\secrow{7}{GPT-6.3 Astra}
Zero-Shot   & 13.3 & 100.0 & 41.7 & 9.0  & 28  & 10 \\
RPent       & 67.2 & 91.7  & 77.3 & 39.6 & 143 & 5 \\
ENPIRE      & 56.7 & 89.5  & 72.8 & 28.8 & 121 & 1 \\
ASPIRE      & 37.2 & 93.1  & 50.0 & 28.7 & 79  & 5 \\
EmbodiedEvo & 68.9 & 89.9  & 76.1 & 45.2 & 147 & 8 \\
RoboRSI     & 50.0 & 78.9  & 64.9 & 24.2 & 109 & 4 \\
SEEK        & 20.6 & 61.7  & 43.3 & 9.2  & 47  & 8 \\
\bottomrule
\end{tabularx}
\caption{\textbf{Retention, conditional transfer, and verification outcomes.} Retention is the ratio of held-out to Dev success, and the last two columns count the final-state passes that the trajectory monitor confirmed and rejected.}
\label{tab:bootstrap_audit}
\end{table}

\begin{table}[!ht]
\apptable\setlength{\tabcolsep}{3.4pt}
\begin{tabularx}{\textwidth}{lYYYYYYYYYYYY}
\toprule
\multirow{2}{*}{\textbf{Harness}} & \banners{6}{Gemini 4 Neon} & \banners{6}{GPT-6.3 Astra} \\
 & \textbf{Artic.} & \textbf{Compl.} & \textbf{Trans.} & \textbf{Sort.} & \textbf{Spatial} & \textbf{Detour} & \textbf{Artic.} & \textbf{Compl.} & \textbf{Trans.} & \textbf{Sort.} & \textbf{Spatial} & \textbf{Detour} \\
\midrule
Zero-Shot   & 13.9 & 6.7 & 36.7 & 26.7 & 23.3 & 45.8 & 5.6 & 6.7 & 6.7 & 10.0 & 26.7 & 29.2 \\
RPent       & \best{44.4} & \secbest{53.3} & 30.0 & 36.7 & \secbest{40.0} & 41.7 & \best{77.8} & \secbest{66.7} & \secbest{73.3} & 56.7 & \best{60.0} & \secbest{66.7} \\
ENPIRE      & 27.8 & \best{60.0} & \secbest{50.0} & \secbest{40.0} & \best{46.7} & \best{75.0} & 50.0 & 56.7 & 56.7 & \best{66.7} & \secbest{56.7} & 54.2 \\
ASPIRE      & \zval & 13.3 & 26.7 & 16.7 & 36.7 & 20.8 & 44.4 & 40.0 & 33.3 & 23.3 & 40.0 & 41.7 \\
EmbodiedEvo & \secbest{36.1} & 50.0 & 46.7 & 36.7 & 36.7 & 58.3 & \secbest{72.2} & \secbest{66.7} & \best{76.7} & \secbest{63.3} & 53.3 & \best{83.3} \\
RoboRSI     & 30.6 & 50.0 & \best{53.3} & \best{50.0} & 36.7 & \secbest{62.5} & 52.8 & \best{70.0} & 60.0 & 43.3 & 26.7 & 45.8 \\
SEEK        & 5.6 & 16.7 & 16.7 & 3.3 & 16.7 & 20.8 & 19.4 & 13.3 & 6.7 & 23.3 & 33.3 & 29.2 \\
\bottomrule
\end{tabularx}
\caption{\textbf{Held-out success (\%) by capability domain.} \textbf{Bold} and \underline{underlined} values mark the best and second-best nonzero results per backbone.}
\label{tab:domain_breakdown}
\end{table}

\paragraph{Practice and budget audit.}
\cref{tab:stage1_timeout_audit} shows how each harness used its budgets. Mean $K$ is the number of Stage~1 rollouts consumed per family under early stopping, and mastery is the share of families on which a harness passed two distinct Dev seeds. For Stage~2, the table gives the share of the 210 episodes that hit the wall-clock ceiling or the 35-step cap, along with the mean duration of passing and failing episodes. Timeouts are rare except for RoboRSI on GPT-6.3~Astra, as only 1.5\% of all Gemini~4~Neon episodes and a single GPT-6.3~Astra episode from the other six harnesses reach the ceiling. The similar mean durations of about 607\,s for Zero-Shot, RoboRSI, and SEEK on Gemini~4~Neon (\cref{tab:time_metrics}) therefore reflect long episodes rather than truncation. ASPIRE and SEEK instead run out of steps, with about 77\% of ASPIRE's failed held-out episodes and 82--92\% of SEEK's ending at the step cap on the two backbones.

\begin{table}[!ht]
\apptable
\begin{tabularx}{\textwidth}{lYYYYY}
\toprule
\multirow{2}{*}{\textbf{Harness}} & \bannerw{2}{Stage 1 Practice} & \banners{3}{Stage 2 Episodes} \\
 & \textbf{Mean $K$} & \textbf{Mastery (\%)} & \textbf{Timeout (\%)} & \textbf{Step Cap (\%)} & \textbf{Pass / Fail (s)} \\
\midrule
\secrow{6}{GPT-6.3 Astra}
Zero-Shot   & --   & --   & \zval & 56.7 & 111.2 / 154.0 \\
RPent       & 3.03 & 80.0 & \zval & 16.7 & 179.6 / 220.5 \\
ENPIRE      & 3.43 & 80.0 & \zval & 23.3 & 217.6 / 231.9 \\
ASPIRE      & 5.10 & 36.7 & 0.5   & 56.7 & 249.4 / 296.1 \\
EmbodiedEvo & 3.33 & 80.0 & \zval & 19.5 & 230.4 / 314.1 \\
RoboRSI     & 4.27 & 66.7 & 31.0  & 3.8  & 541.8 / 683.4 \\
SEEK        & 5.03 & 43.3 & \zval & 82.4 & 126.2 / 140.7 \\
\midrule
\secrow{6}{Gemini 4 Neon}
Zero-Shot   & --   & --   & 2.9   & 50.5 & 469.2 / 652.5 \\
RPent       & 4.00 & 63.3 & \zval & 21.0 & 369.2 / 508.5 \\
ENPIRE      & 4.00 & 76.7 & 0.5   & 25.7 & 354.4 / 490.7 \\
ASPIRE      & 5.53 & 16.7 & 0.5   & 65.7 & 318.1 / 509.7 \\
EmbodiedEvo & 5.50 & 36.7 & 1.0   & 31.0 & 354.0 / 536.3 \\
RoboRSI     & 4.07 & 56.7 & 1.0   & 13.8 & 514.9 / 686.1 \\
SEEK        & 4.53 & 56.7 & 4.8   & 86.7 & 537.4 / 617.7 \\
\bottomrule
\end{tabularx}
\caption{\textbf{Use of the practice and time budgets.} Timeout and Step Cap give the share of Stage~2 episodes that reach the wall-clock ceiling (720\,s on GPT-6.3~Astra, 1,080\,s on Gemini~4~Neon) and the 35-step limit.}
\label{tab:stage1_timeout_audit}
\end{table}

\paragraph{Significance tests.}
\cref{tab:pairwise_sig} reports two-sided paired bootstrap tests, again with 10,000 resamples of the task families, for the comparisons discussed in \cref{sec:res_main,sec:res_diagnostics}. Differences in held-out success are taken over the 180 held-out episodes and differences in $\mathrm{AT\text{-}SR}(600)$ over all 210 episodes, as in \cref{tab:time_metrics}. In the row that compares the best adaptive harness with Zero-Shot, the leader is chosen per metric, namely EmbodiedEvo for held-out success and RPent for the anytime score on GPT-6.3~Astra, and ENPIRE for both on Gemini~4~Neon.

\begin{table}[!ht]
\apptable
\begin{tabularx}{\textwidth}{lYYYYYYYY}
\toprule
\multirow{2}{*}{\textbf{Comparison}} & \banners{4}{GPT-6.3 Astra} & \banners{4}{Gemini 4 Neon} \\
 & $\boldsymbol{\Delta}$\textbf{OOD} & $\boldsymbol{p}$ & $\boldsymbol{\Delta}$\textbf{AT-SR} & $\boldsymbol{p}$ & $\boldsymbol{\Delta}$\textbf{OOD} & $\boldsymbol{p}$ & $\boldsymbol{\Delta}$\textbf{AT-SR} & $\boldsymbol{p}$ \\
\midrule
EmbodiedEvo vs.\ RPent & 1.7 & 0.739 & \textminus 4.6 & 0.095 & 2.2 & 0.672 & 3.1 & 0.276 \\
EmbodiedEvo vs.\ ENPIRE & 12.2 & \textbf{0.031} & 6.4 & \textbf{0.047} & \textminus 5.0 & 0.284 & \textminus 1.0 & 0.707 \\
RPent vs.\ ENPIRE & 10.6 & \textbf{0.007} & 11.0 & \textbf{\textless 0.001} & \textminus 7.2 & 0.201 & \textminus 4.1 & 0.152 \\
ENPIRE vs.\ RoboRSI & 6.7 & 0.257 & 28.0 & \textbf{\textless 0.001} & 2.2 & 0.633 & 11.4 & \textbf{\textless 0.001} \\
EmbodiedEvo vs.\ RoboRSI & 18.9 & \textbf{0.001} & 34.4 & \textbf{\textless 0.001} & \textminus 2.8 & 0.616 & 10.4 & \textbf{\textless 0.001} \\
RPent vs.\ RoboRSI & 17.2 & \textbf{0.001} & 38.9 & \textbf{\textless 0.001} & \textminus 5.0 & 0.408 & 7.3 & \textbf{0.001} \\
\addlinespace[3pt]
Best adaptive vs.\ Zero-Shot & 55.6 & \textbf{\textless 0.001} & 36.9 & \textbf{\textless 0.001} & 23.9 & \textbf{\textless 0.001} & 13.4 & \textbf{\textless 0.001} \\
ASPIRE vs.\ Zero-Shot & 23.9 & \textbf{\textless 0.001} & 11.1 & \textbf{0.002} & \textminus 6.1 & 0.081 & 2.5 & 0.120 \\
SEEK vs.\ Zero-Shot & 7.2 & \textbf{0.046} & 6.8 & \textbf{0.024} & \textminus 11.7 & \textbf{0.006} & \textminus 3.9 & \textbf{0.017} \\
\bottomrule
\end{tabularx}
\caption{\textbf{Paired bootstrap tests between harnesses.} Differences are the first harness minus the second, in points, and $p$-values below 0.05 are in bold.}
\label{tab:pairwise_sig}
\end{table}

\paragraph{Evolved artifacts of EmbodiedEvo.}
To understand why EmbodiedEvo loses ground to ENPIRE when moving from GPT-6.3~Astra to Gemini~4~Neon, we inspected the frozen Stage~1 skill files of all 30 families on both backbones. On GPT-6.3~Astra the artifacts stay concise, at about 172 lines of Python per task, and contain no hardcoded workspace coordinates. On Gemini~4~Neon they expand roughly fourfold to about 720 lines per task and frequently hardcode 3D coordinates, which is consistent with the drop in Stage~1 mastery from 80.0\% to 36.7\% (\cref{tab:stage1_timeout_audit}).

\FloatBarrier
\section{Controlled Ablation Results}
\label{app:ablations}

The ablations of \cref{sec:res_ablations} are run with GPT-6.3~Astra on a panel of six task families, three single-arm (S02, S11, and S13) and three bimanual (D01, D05, and D13), that together cover all six capability domains. Every condition is evaluated on the 6 development (Dev) and 36 held-out episodes of this panel, on which the ranking of the harnesses agrees closely with that of the full suite (Kendall's $\tau_b = 0.81$). \cref{tab:ablations_full} lists all conditions, with success and the anytime score computed over the held-out episodes and wall-clock time averaged over all 42 episodes and accumulated across attempts in the retry rows. Three details complement the discussion in the main text. With $K{=}10$, early stopping ends practice after about seven rollouts per family on average, and the small drop relative to $K{=}6$ is concentrated in a single family (D05). Without the freeze, EmbodiedEvo rewrites its skill and lesson files in every Stage~2 episode, which is the source of its inflated held-out accuracy. Privileged depth and object poses, finally, do not help EmbodiedEvo on the sweeping task D13, where it fails all six held-out episodes but solves four of them from RGB, as coarse object poses cannot stand in for closed-loop contact skills. With 36 held-out episodes per condition, a 95\% Wilson interval on a success rate spans roughly $\pm$15 points, so differences of a few points between rows are indicative at most.

\begin{table}[!ht]
\apptable
\begin{tabularx}{\textwidth}{lZ{.8}Z{.85}Z{.7}Z{1.45}Z{1.2}}
\toprule
\multirow{2}{*}{\textbf{Ablation Setting}} & \banners{3}{Success Rate (\%)} & \bannerd{2}{Time-Aware} \\
 & \textbf{Dev SR} & \textbf{OOD SR} & \textbf{Gap} & \textbf{AT-SR}$_{\mathbf{OOD}}$\textbf{(600)} & \textbf{Avg Wall (s)} \\
\midrule
\secrow{6}{Reference configurations}
\rowcolor{refrow}
\textbf{EmbodiedEvo, standard} & 83.3 & 61.1 & 22.2 & 40.9 & 237.8 \\
\rowcolor{refrow}
\textbf{Zero-Shot, standard} & 16.7 & 11.1 & 5.6 & 9.2 & 139.6 \\
\midrule
\secrow{6}{Practice budget (EmbodiedEvo)}
\quad $K{=}0$, no practice & 33.3 & 44.4 & \textminus 11.1 & 19.3 & 369.3 \\
\quad $K{=}2$ & 50.0 & 47.2 & 2.8 & 28.6 & 316.4 \\
\quad $K{=}4$ & 66.7 & 55.6 & 11.1 & 33.5 & 288.1 \\
\quad $K{=}10$ & 66.7 & 52.8 & 13.9 & 34.3 & 277.0 \\
\midrule
\secrow{6}{Privileged observations}
\quad EmbodiedEvo + simulator depth and 3D poses & 66.7 & \best{63.9} & 2.8 & \best{44.4} & \best{207.8} \\
\quad Zero-Shot + simulator 3D poses & \best{33.3} & \best{19.4} & 13.9 & \best{16.9} & \best{106.9} \\
\midrule
\secrow{6}{Freeze and test-time controls (EmbodiedEvo)}
\quad Unfrozen artifacts & \best{100.0} & \best{77.8} & 22.2 & \best{47.0} & 274.1 \\
\quad Three attempts per instance & \best{100.0} & \best{80.6} & 19.4 & \best{42.6} & 450.9 \\
\quad Binary reward feedback at test time & \best{100.0} & 58.3 & 41.7 & 33.9 & 323.7 \\
\midrule
\secrow{6}{Reasoning effort in Stage 2 (EmbodiedEvo)}
\quad Low effort & 83.3 & 61.1 & 22.2 & 40.1 & 248.3 \\
\quad High effort & \best{100.0} & \best{69.4} & 30.6 & 26.6 & 440.3 \\
\midrule
\secrow{6}{Memory-based harness (RPent)}
\rowcolor{refrow}
\textbf{RPent, standard} & 50.0 & 63.9 & \textminus 13.9 & 44.5 & 189.4 \\
\quad $K{=}0$, empty memory & 16.7 & 38.9 & \textminus 22.2 & 27.3 & 204.3 \\
\quad Three attempts per instance & \best{66.7} & \best{75.0} & \textminus 8.3 & \best{47.6} & 330.6 \\
\bottomrule
\end{tabularx}
\caption{\textbf{Controlled ablations on GPT-6.3~Astra over the six-family panel (42 episodes per row).} Shaded rows are the standard configurations ($K{=}6$, RGB only, frozen artifacts, medium effort), and highlighted cells improve on the matched standard row.}
\label{tab:ablations_full}
\end{table}

\end{document}